\documentclass[11pt]{article}
\def\preprintbuild{}
\newcommand{\paperauthors}{%
 \textbf{Haoyu Wang\textsuperscript{1}},
 \textbf{Zhiyu Yang\textsuperscript{2}},
 \textbf{Zhen Wang\textsuperscript{3}},
 \textbf{Hanqing Wang\textsuperscript{4}}, \\
 \textbf{Kaichen Huang\textsuperscript{1}},
 \textbf{Shuo Wang\textsuperscript{5,\dag}},
 \textbf{Bo An\textsuperscript{1,\dag}}
\\
 \textsuperscript{1}Nanyang Technological University\quad
 \textsuperscript{2}University of Texas at Dallas\quad
 \textsuperscript{3}Nanjing University
\\
 \textsuperscript{4}Shanghai University of Finance and Economics\quad
 \textsuperscript{5}Tsinghua University
}
\ifdefined\preprintbuild\else\documentclass[11pt]{article}\fi

\ifdefined\preprintbuild
  \usepackage[preprint]{acl}
\else
  \usepackage[review]{acl}
\fi

\usepackage{times}
\usepackage{latexsym}
\usepackage[T1]{fontenc}
\usepackage[utf8]{inputenc}
\usepackage{microtype}
\usepackage{inconsolata}
\usepackage{graphicx}
\usepackage{booktabs}
\usepackage{array}
\usepackage{amsmath}
\usepackage{amssymb}
\usepackage{xcolor}
\usepackage{enumitem}



\newcommand{\bench}{\textsc{Vendor Onboarding}}

\title{Remembering Is Not Being Right:\\Long-Horizon Agents Hold State but Do Not Check It}

\providecommand{\paperauthors}{Anonymous ACL submission}
\author{\paperauthors}

\begin{document}
\maketitle
\ifdefined\preprintbuild
\begingroup\renewcommand\thefootnote{}\footnotetext{\textsuperscript{\dag}Corresponding
authors.}\endgroup
\fi

\begin{abstract}
Language agents are now given work that runs far longer than one context
window. Such work depends on state, what has been received, decided and
promised so far, and agent systems hold it by compacting the context and by
letting the agent write files. Whether held state stays correct is hard to
study: in existing long-horizon benchmarks a failure may come from a hard
step or from wrong state, and worlds that react to the agent leave no
matched runs to compare. We present \textsc{Vendor
Onboarding}\ifdefined\preprintbuild\footnote{\url{https://github.com/R0k1e/vendor-onboarding}}\fi,
a scalable, controllable testbed in which every step is easy on its own, the
amount of state is set by parameters, and a fixed stream of events gives
every action a reference. Evaluating four frontier models in four agent
harnesses, we find two failure patterns: one model misses required actions
as its context grows, and the others act on wrong values, some from
records and programs they wrote themselves. Controlled interventions show
that compaction ends the first pattern but leaves the second, and that an agent follows its own
record even after the record is silently edited. These results indicate that harnesses should check
the state an agent holds against its source, not only preserve it.
\end{abstract}

\section{Introduction}
\label{sec:intro}

\begin{figure}[t]
\centering
\includegraphics[width=\columnwidth]{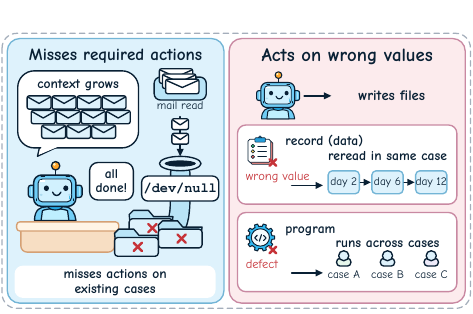}
\vspace{-4pt}
\caption{\textbf{The two failure patterns of long-horizon agents that this paper studies.} Left: as its context
grows, an agent marks mail read without taking it in and misses the actions
its existing cases require. Right: an agent acts on wrong values, part of
them from records and programs it wrote, on later days of the same case and,
through a program, in other cases.}
\label{fig:overview}
\vspace{-10pt}
\end{figure}

Language agents now carry out long-horizon tasks: resolving issues in
software repositories, navigating websites, completing workplace tasks and
running a business over simulated months
\citep{jimenez2024swebench,zhou2024webarena,xu2024theagentcompany,backlund2025vendingbench}.
The length of the tasks they complete keeps growing
\citep{kwa2025measuring}, and a task now routinely outlasts the context
window, the bounded text a model reads at once.

Any task of this length depends on \emph{state}: what earlier steps
established and later steps need, such as which files were already
changed, what was ordered, or what a customer was promised. In a short task
the state is all in the context. In a long one it has to outlast the
context, and a step taken on missing or stale state is wrong, however
capable the model that takes it may be.

Agent systems hold this state in two ways. \emph{Harnesses}, the programs
that run a model with tools, compact the context as it fills
\citep{kang2026acon,sun2026contextfolding}, and agents write files, records of
where their work stands and programs that carry it out
\citep{das2026selfpropagating,fox2026prolong}. Both
make state last. Whether the state they hold is still correct when it is
used remains open.

Existing evaluations cannot answer this, for three reasons. First, they do
not isolate state. The difficulty of a long task has three sources, which we call
\emph{step difficulty}, how hard one step is when everything it needs is at
hand; \emph{depth}, how much history a step depends on; and \emph{breadth},
how much other work is open beside it. Long-horizon benchmarks pose one
large task and set none of the three apart
\citep{backlund2025vendingbench,hu2026ecogym}, and evaluations that place
several tasks in one run
\citep{castillobolado2024beyond,jaye2026corpgen,fu2026firstday} do not set
depth and breadth separately, so a failure cannot be assigned to a hard
step or to wrong state. Second, most of their worlds react to the agent, so
a run with a remedy has no matched run without it
\citep{gonuguntla2026replaygap}. Third, most score a final outcome or a
whole task, which does not say which action failed
(Appendix~\ref{app:benchmarks}).

We build \bench{} (\textsc{VO}), a testbed that separates the three
sources. It instantiates long-horizon work as case handling, a common form
in which state can be set exactly: an agent handles supplier, payment and
risk cases by email, following a written policy. Each step is easy on its own: given the policy,
the short history of one case and one new email, the lowest-scoring model
takes the required action for 119 of 120 rules, yet over 14-day runs it
averages 30 to 51\%. What the run adds is state: two parameters set how
long each case's history grows and how many cases are open at once. The incoming mail is fixed in advance and ignores the agent, so every run faces the same events and each required
action has an exact reference.

We evaluate four frontier models in four harnesses and trace each failed
action to the part of state handling that broke: whether the agent still
held the case, carried its values, chose the right step and sent it
correctly. Two patterns appear (Figure~\ref{fig:overview}). One model
misses required actions: as its context grows it stops taking incoming mail
into the context, sooner under a heavier load. The other three send their
actions with wrong values, more often when an action depends on a longer
history, and part of their failures trace to records and programs the
agents wrote unasked. Interventions test the two ways of holding
state. Daily compaction ends the missed actions and leaves wrong values in
their place, a silent edit to a record the agent is asked to check reaches
the next action in 77\% of edited cases, and advice to rebuild from the mailbox
helps only with daily compaction.
\begin{itemize}[leftmargin=1.1em,itemsep=0.5pt,topsep=1.5pt]
    \item \textbf{A scalable, controllable testbed for long-horizon work
    (\S\ref{sec:benchmark}).} It has steps that are easy on their own, parameters
    that set depth and breadth separately, and a fixed stream of events
    with a reference for every required action.
    \item \textbf{Two failure patterns and where they arise
    (\S\ref{sec:results}).} One model misses required actions as its
    context grows; the others act on wrong values, partly from records
    and programs they wrote.
    \item \textbf{Interventions on the two ways of holding state (\S\ref{sec:interv}).}
    Compaction ends the missed actions and leaves wrong values, an edited
    record steers the next actions, and rebuilding from the mailbox helps
    only once the context is compacted.
\end{itemize}

\section{\bench{}: A Controllable Long-Horizon Testbed}
\label{sec:benchmark}

\begin{figure*}[t]
\centering
\includegraphics[width=\textwidth]{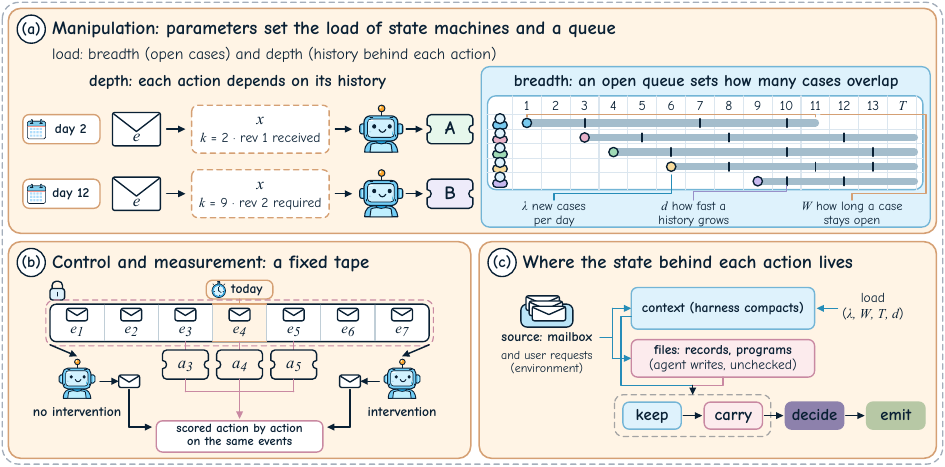}
\vspace{-4pt}
\caption{\textbf{Overview of \textsc{VO}: its load, its fixed tape and the four links of state.}
\textbf{(a)}~Each case is a state machine, so the same mailbox event $e$ requires a
different action under different register values $x$; the history density $d$ sets depth, how much history lies behind an action, and the
arrival rate $\lambda$ and case window $W$ set breadth, how many cases are open at once; the horizon $T$ extends both. \textbf{(b)}~The load is compiled into a fixed
tape that ignores the agent, and the state machine gives every action its reference,
so runs with and without an intervention are scored action by action on the
same events. \textbf{(c)}~The state behind each action comes from the mailbox and the user's requests and
is held in the context or in files the agent writes; keep and carry hold it, and decide and emit use it.}
\label{fig:construction}
\vspace{-8pt}
\end{figure*}

\textsc{VO} is built in three steps (Figure~\ref{fig:construction}): a
task whose every action depends on its case's history, stated exactly by a
state machine (\S\ref{sec:task}, \S\ref{sec:efsm}); a load with two axes,
depth and breadth, each set by its own parameters
(\S\ref{sec:load}); and a fixed tape with a reference for every action
(\S\ref{sec:tape}), on which each failure is placed on one of four links of
state handling (\S\ref{sec:chain}).

\subsection{Email Casework Under One Policy}
\label{sec:task}

Case work advances many cases at once, each by what its own data allows
next \citep{vanderaalst2005case}, and information workers switch among
about ten units of work \citep{gonzalez2004constant}. In \textsc{VO} the agent coordinates three \emph{families} of case, \emph{supplier onboarding},
\emph{payment verification} and \emph{risk review}, under one
natural-language policy that states every transition, document revision
requirement, pause and resume rule and escalation
(Appendix~\ref{app:policy}). Each simulated business day has two turns. In
the \emph{mail turn}, supplier emails and requests from the user, an internal colleague, arrive and the
agent sends the required emails and internal messages. In the \emph{report turn}, it
files a status report on all open cases and sends the follow-ups
whose waiting timers have expired. The agent works through the standard
tools of its harness: a mail client, a shell and file access. \textsc{VO} does not
prescribe how the agent holds state: whether to rely on its conversation
or to write records and programs is its own choice. By design the mailbox keeps no sent
mail, so the agent also holds what it sent.

One email shows why history matters. When a supplier writes that a
document requirement has been revised, the agent must tell procurement that
its review is stale if the document was already submitted, ask for a
replacement if an older revision was received, and ask for the document if
none was. The email is the same in all three cases; what differs is what
the case has been through.

\subsection{Each Case Is a State Machine}
\label{sec:efsm}

We state this dependence exactly by making each case an extended
finite-state machine \citep[EFSM;][]{cheng1993efsm}: a finite set of
locations, such as waiting for documents, plus \emph{registers} that
remember facts about the case. For a case of family $f$ the machine is
$M_f = (L_f, X_f, \Sigma_f, A_f, \delta_f)$, with locations $L_f$, register
values $X_f$, events $\Sigma_f$, actions $A_f$ and a transition function
$\delta_f$ (Appendix~\ref{app:efsm}). The
registers hold the required, received and approved revision of each
document, review findings, a pause flag, and a case counter $k$, the number
of events the case has had. The mail never states $k$; it follows only from
the case's whole history, so an action carries the right $k$ only if the
agent has tracked, or rechecks, every event of its case. An event $e$ moves
a case at location $\ell$ with register values $x$ to a new location
$\ell'$ and values $x'$ by
\begin{equation}
\small
(\ell', x', a) = \delta_f(\ell, x, e), \qquad a \in A_f \cup \{\varnothing\},
\label{eq:transition}
\end{equation}
where exactly one of 120 guarded rules, 36 supplier, 48 payment and 36
risk, applies. It requires either silence, $a = \varnothing$, or one action
\begin{equation}
\small
a = (\chi, u, m, o, r, k),
\label{eq:action-tuple}
\end{equation}
sent on channel $\chi$, external email or internal message, to recipient $u$
about document $m$ with operation $o$, revision $r$ and case counter $k$.

\begin{figure*}[t]
\centering
\includegraphics[width=0.78\textwidth]{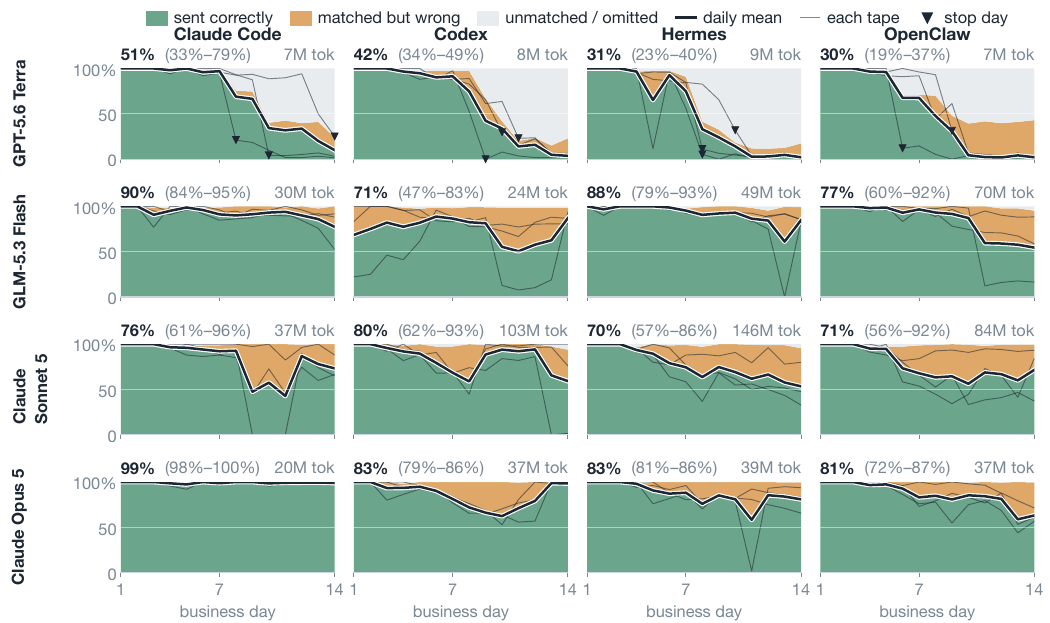}
\vspace{-4pt}
\caption{\textbf{Daily outcomes of the 16 model--harness pairs.} Each panel shows, by business day, the share of required actions
sent correctly, sent wrong and missed, averaged over three tapes, with thin lines for single tapes.
Headers give mean strict accuracy, its tape range and tokens per run; downward triangles mark stop days. GPT-5.6 Terra stops in every harness; GLM-5.3 Flash, Claude Sonnet~5 and
Claude Opus~5 never stop and send their actions, wrongly at rates that differ by stack.}
\label{fig:main}
\vspace{-8pt}
\end{figure*}

Applying $\delta_f$ to a case's events $e_1, \dots, e_i$ in turn gives the
required action after the $i$-th, which we write $a_i = \alpha(e_{1:i})$.
The property the example showed is that the same event $e$ can require
different actions after different histories of its case: for two event
sequences $h$ and $h'$, each followed by $e$,
\begin{equation}
\small
\alpha(h \cdot e) \neq \alpha(h' \cdot e).
\label{eq:history}
\end{equation}
This holds for 20 of the 61 event types.

\subsection{The Load: Depth and Breadth}
\label{sec:load}
\label{sec:queueing}

The load on a required action is the state behind it, and it has two axes.
Its \emph{depth} $D(a_i)$ is how much of its case's history decides it:
the number of events, $e_i$ included, whose removal changes $a_i$ in any
field but $k$ or makes the sequence illegal. Its \emph{breadth} $B_t$ is the number of cases open on its day $t$.

Cases arrive and progress as in an open queue \citep{schroeder2006open}.
On each day $\text{Poisson}(\lambda)$ new cases open, a case stays open for
at least $W$ days, and on each later day it receives its next event with
probability $d$. Over a horizon of $T \le W$ days,
\begin{equation}
\small
\mathbb{E}[B_t] = \lambda t \;\; (t \le W), \qquad \mathbb{E}[n_\tau] = 1 + d\,\tau,
\label{eq:load}
\end{equation}
where $n_\tau$ is the number of events of a case open for $\tau$ days,
which bounds the depth of its actions. Breadth thus depends on the
\emph{arrival rate} $\lambda$ and the \emph{window} $W$ and not on $d$, and
the growth of a history depends on the \emph{history density} $d$ and not
on $\lambda$: the two axes are set separately, and $T$ extends both
(Appendix~\ref{app:tape-distribution}). Each event follows the policy's standard
progression and with probability $0.15$ takes another valid branch, such as
an approval out of order. The four parameters are
\begin{center}
\small\setlength{\tabcolsep}{4pt}
\begin{tabular}{@{}lll@{}}
\toprule
 & Meaning & Sets \\
\midrule
$d$ & chance of a next event per day & depth \\
$\lambda$ & new cases per day & breadth \\
$W$ & days a case runs before closing & breadth \\
$T$ & days in a run & both \\
\bottomrule
\end{tabular}
\end{center}

\subsection{A Fixed Tape with a Reference per Action}
\label{sec:tape}

A seed fixes the \emph{tape}, the complete event stream of a run, and
names it. The tape is open-loop: it does
not depend on what the agent sends, which avoids the replay gap of
closed-loop worlds \citep{gonuguntla2026replaygap}, so every agent and every
intervention faces the same events. On these events the EFSM gives each
required action its reference $a_i$, set by the policy and the
case's events alone (Appendix~\ref{app:vo-design-detail}).

\label{sec:scoring}
\emph{Strict accuracy}, our primary metric, credits a required action only
if a sent message matches all six fields of Eq.~\eqref{eq:action-tuple}, its
turn window, its multiplicity and its required attachment; omissions count as
errors, and sends that no action requires are not scored
(Appendix~\ref{app:state-protocol}). Strict accuracy factors into the
\emph{attempt rate}, the share of required actions that some send matches,
right or wrong, and the accuracy among attempted actions, which separates
missed actions from wrong ones. A run's \emph{stop day} is the
first day from which its attempt rate stays below 0.5 until the run ends,
and a run that has a stop day is said to \emph{stop} on that day.

\subsection{Four Links of State}
\label{sec:chain}

Eq.~\eqref{eq:transition} names what every required action needs. To send
$a_i$ the agent must \emph{keep} the case and its pending event or timer
$e_i$, \emph{carry} the register values $x$ across the days since they
were set, \emph{decide} the transition $\delta_f$ from the case's location
$\ell$ under the policy and \emph{emit} $a_i$ through the mail client. Keep and
carry hold state, and decide and emit use it. That state comes from one
\emph{source}, the mailbox and the user's requests, and lives in two places
(Figure~\ref{fig:construction}c). The first is the \emph{context}, which the
harness manages and compacts as it grows. The second is \emph{files}: the
records and programs the agent writes and reuses on later days. A record
holds a case's values and a program a procedure for handling cases, so a
wrong record breaks carry and a defective program whichever link it
performs. Neither is checked against the source by any part of the harness, and
going back to it takes context.

We attribute each failed required action to the first link it breaks
(Appendices~\ref{app:erroraudit} and~\ref{app:analysis-provenance}): keep when no action is sent that day for the case's
event or expired timer; carry when a register-derived field, the case
counter or a document revision, is wrong; decide when the operation,
document or policy-chosen recipient or channel is wrong given a correct
counter and revision; and emit when the send is malformed, duplicated, unattached or
mistimed. A stopped run breaks keep for good from its stop day;
before it, an omission is a keep failure without a stop. A carry
failure does not say where its value was held (\S\ref{sec:failure-segments}).
Carry is scored on the counter and the revision, the registers an action
echoes. A wrong step with both correct is a decide failure, possibly
from other state, so decide bounds remaining step difficulty from
above (Appendix~\ref{app:erroraudit}).

\section{Two Failure Patterns: Missed Actions and Wrong Values}
\label{sec:experiments}
\label{sec:results}
\label{sec:relations}
\label{sec:main}

\begin{figure}[t]
\centering
\includegraphics[width=\columnwidth]{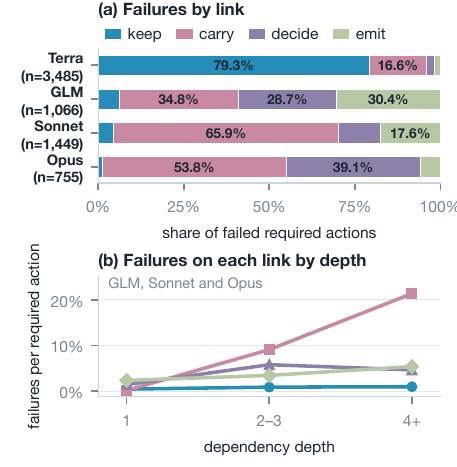}
\caption{\textbf{Failed actions by the link they break first.}
\textbf{(a)} Each model's failed actions by first broken link, over its 12
runs (Appendix~\ref{app:erroraudit} gives each stack). \textbf{(b)}
Failures per required action on each link by dependency depth, for GLM,
Sonnet and Opus. Terra fails on keep; in the others carry failures rise
with depth.}
\label{fig:error-models}
\end{figure}

Placed on the four links, the failures show two patterns
(Figures~\ref{fig:main} and~\ref{fig:error-models}a): Terra misses required
actions, breaking the keep link, and GLM, Sonnet and Opus send wrong actions, most often in a carried
value, part of them from their own files.

\paragraph{Experimental setup.}
We cross four models, GPT-5.6 Terra \citep{openai2026terrapricing},
GLM-5.3 Flash \citep{zai2026glm53flash}, Claude Sonnet~5 and Claude Opus~5
\citep{anthropic2026models}, called Terra, GLM, Sonnet and Opus below, with
four harnesses, Claude Code \citep{anthropic2026claudecode}, Codex
\citep{openai2026codex}, Hermes \citep{nous2026hermes} and OpenClaw
\citep{openclaw2026}. Each of the 16 model--harness pairs, or \emph{stacks},
written as in Terra/Codex, runs once, in one session, on each of three
tapes, named by their seeds 9828, 1007 and 4242. The tapes use
$d{=}0.7$, $\lambda{=}7$, $W{=}20$ and $T{=}14$, the middle cell of the
load grid of \S\ref{sec:keep}, with about 100 cases open on day~14. This
gives the 48 runs and 22,448 required actions of the \emph{main matrix}
(Appendix~\ref{app:setup}). One run averages 101 to 791 model
calls, 6.5 to 146 million input tokens and \$2.56 to \$38.15, at 30.5\% to 99.2\% accuracy
(Table~\ref{tab:matrix}). Repeated runs of a stack on a tape vary
(Appendix~\ref{app:state-protocol}), so we compare stacks only where tape ranges are disjoint.

\paragraph{Steps are easy in isolation.}
Given only the policy, the minimal history of one case and one event, Terra,
the lowest-scoring model, produces the exact required action for 119 of the
120 rules and the exact report row for all 120
(Appendix~\ref{app:vo-design-detail}). Over the 14-day runs the same model
averages 30 to 51\% across harnesses: what the runs add is state.

\begin{table}[t]
\centering\footnotesize\setlength{\tabcolsep}{2.6pt}
\begin{tabular}{@{}llrrrrr@{}}
\toprule
Model & Harness & Acc. & Calls & In (M) & Out (k) & \$ \\
\midrule
Terra & Claude Code & 51.0 & 104 & 6.5 & 64 & 7.56 \\
 & Codex & 42.4 & 122 & 7.9 & 52 & 2.56 \\
 & Hermes & 30.6 & 135 & 9.2 & 48 & 7.87 \\
 & OpenClaw & 30.5 & 101 & 6.8 & 35 & 6.57 \\
\addlinespace
GLM & Claude Code & 90.0 & 349 & 29.7 & 725 & 4.81 \\
 & Codex & 71.2 & 256 & 23.8 & 273 & 3.70 \\
 & Hermes & 87.7 & 301 & 48.2 & 513 & 6.61 \\
 & OpenClaw & 76.7 & 534 & 69.2 & 590 & 10.41 \\
\addlinespace
Sonnet & Claude Code & 76.4 & 399 & 36.4 & 726 & 18.84 \\
 & Codex & 80.5 & 791 & 102.7 & 725 & 31.00 \\
 & Hermes & 69.5 & 560 & 145.7 & 543 & 36.19 \\
 & OpenClaw & 70.8 & 622 & 83.2 & 937 & 29.55 \\
\addlinespace
Opus & Claude Code & 99.2 & 239 & 19.5 & 426 & 25.99 \\
 & Codex & 83.4 & 326 & 36.4 & 412 & 32.40 \\
 & Hermes & 82.6 & 223 & 38.7 & 355 & 30.27 \\
 & OpenClaw & 80.7 & 306 & 36.8 & 586 & 38.15 \\
\bottomrule
\end{tabular}

\caption{\textbf{Results and cost of the 16 stacks on the main matrix.}
Each row is the mean of one stack's three runs, per 14-day run: strict
accuracy (\%), model calls, input tokens in millions (cached included),
output tokens in thousands and list-price dollars
(Appendix~\ref{app:daily}). Opus/Claude Code is the most accurate stack,
with fewer input tokens than any Sonnet stack.}
\label{tab:matrix}
\end{table}

\subsection{Keep: Terra Misses Required Actions}
\label{sec:keep}

\begin{figure}[t]
\centering
\includegraphics[width=\columnwidth]{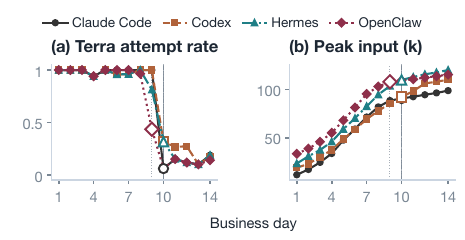}
\vspace{-14pt}
\caption{\textbf{Terra's attempted actions and context size by day in the four harnesses, tape 9828.} \textbf{(a)}~Share of required
actions attempted each day; \textbf{(b)}~peak input per call in thousands of
tokens. Open markers and vertical lines give the stop day. Terra stops on day~9 or~10 at 91k--110k tokens, while its context still grows; no Terra run compacts within its 14 days.}
\label{fig:stop-main}
\vspace{-8pt}
\end{figure}

Terra stops in 11 of 12 runs, in all four harnesses: ten between days 6 and
11 and one, in Claude Code, on the last day. It stops while its context is
still growing and before the harness first compacts
(Figure~\ref{fig:stop-main}): on tape 9828 at 91k--110k tokens of input on
the stop day, and in Codex over the load grid at 77k--118k on the day before
it (Table~\ref{tab:after}). From the stop day on tape 9828 it completes 0
of 818 mail-triggered actions on existing cases, yet it still answers user
requests and, in three harnesses, opens new cases (Table~\ref{tab:trigger}).

\paragraph{A stop is quiet.}
Terra reports no problem when it stops: it keeps taking turns and does less
in each. Across the 11 stopped runs its daily output falls to 16--55\% of
that of the three days before, and in Codex its reasoning tokens fall from
1,500--2,400 a day on days 5 to 7 to 150--360. On day~10 of tape 9828,
Terra/Codex says it is reading all 44 new messages, lists their
subject lines, reads the 44 bodies into \texttt{/dev/null}, sends
reminders with fixed wording, states that it read all 44, and copies the
day-9 report as the day-10 report (Appendix~\ref{app:stop-case}).

\begin{table}[t]
\centering\footnotesize
\begin{tabular}{@{}lccc@{}}
\toprule
 & $d{=}0.4$ & $d{=}0.7$ & $d{=}1.0$ \\
\midrule
$\lambda{=}4$ & 3.6 (--) & 45.6 (11) & 40.4 (11) \\
$\lambda{=}7$ & 7.9 (--) & 47.4 (10) & 62.4 (8) \\
$\lambda{=}10$ & 51.6 (10) & 54.0 (10) & 84.4 (6) \\
\bottomrule
\end{tabular}
\caption{\textbf{Keep failures of Terra/Codex over the load grid.} Each cell is one 14-day run: required actions never sent, in percent, with the stop day in parentheses; both follow the arrival rate $\lambda$ and the history density $d$.}
\label{tab:grid-keep}
\end{table}

\paragraph{A heavier load stops Terra/Codex sooner.}
Stopping follows both axes of the load (Table~\ref{tab:grid-keep}):
Terra/Codex's keep failures rise with $\lambda$ at every $d$ and with $d$ in five of six
steps, and the heaviest cell stops on day~6 (Figure~\ref{fig:grid}). At
the lightest cell Terra works all 14 days and begins discarding mail
when the same settings run to 28. Opus/Claude Code never stops in its seven
grid cells or over 28 days and 16 compactions (Appendix~\ref{app:first}).

\subsection{Carry: The Other Models Act on Wrong Values}
\label{sec:failure-analysis}

We attribute all 6,755 failed required actions to their first broken link
(Figure~\ref{fig:error-models}a). Terra fails on the keep link: 79.3\% of its
3,485 failures are required actions it never sends. For the other three
models, 53.0\% of their 3,270 failures carry a wrong case counter or
revision, whatever the attribution order
(Appendix~\ref{app:erroraudit}). Carry is the largest link for Sonnet and
Opus; GLM spreads over three. Most
wrong values are the case counter, the field that no message states and
the agent must carry (\S\ref{sec:efsm}): 1,161 of the 1,732 carry failures
are wrong only in it, and without them decide leads with 36.8\% and carry
follows with 27.1\% (Appendix~\ref{app:state-robustness}).

\paragraph{Carry failures rise with depth; decide rises once.}
Depth 1 is the action that opens a case, with nothing yet to carry. There
Opus, Sonnet and GLM are 99.5\%, 95.1\% and 92.1\% correct, and over the
three models carry failures are 0.2\% of required actions, against
21.4\% at depth 4 or more (Figure~\ref{fig:error-models}b). The rise is the counter's: from depth 2 to 3 to depth
4 or more, counter-only failures go from 6.7\% to 18.6\% and
revision failures from 2.4\% to 2.7\%. Depth varies within a day,
and the rise holds at both breadths that have deep actions
(Table~\ref{tab:link-grid}).

\paragraph{Decide and emit: wrong steps and failed sends.}
The 776 decide failures are wrong steps sent with a correct counter and revision. They rise once, from 1.5\% on opening actions to 5.8\% at depth 2 to 3,
and are then flat. The 624 emit failures are right steps whose message fails. They do not follow depth; they concentrate in GLM (324) and
late in a run, where a mail program GLM wrote and reuses
sends a dash as the body (\S\ref{sec:failure-segments}, Table~\ref{tab:fault-fields}).

\begin{figure}[t]
\centering
\includegraphics[width=\columnwidth]{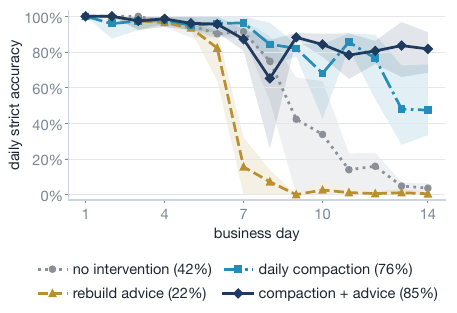}
\caption{\textbf{Daily strict accuracy of Terra/Codex under the four
combinations of daily compaction and rebuild advice.} Lines are means over
three tapes and bands their ranges; the legend gives each condition's
14-day accuracy. Compaction keeps Terra/Codex working, and rebuild advice
helps only with it.}
\label{fig:interv}
\end{figure}

\paragraph{GLM's and Sonnet's failures recur over the days of a case.}
A value carried wrong once should fail again on the case's next action.
Of the 6,755 failures, 79.0\% lie in sequences of two or more consecutive
failures within a case (Table~\ref{tab:failure-segments}). Against a
permutation null (Appendix~\ref{app:robustness}), GLM and Sonnet
exceed theirs by more than 14 points.

\paragraph{The same model carries no wrong value in one harness.}
Opus/Claude Code fails 11 of 1,403 required actions, none on the carry
link; in the other three harnesses Opus fails 233 to 264, 123 to 143 on
carry (Table~\ref{tab:chain-stacks}). Two things differ: in Claude Code it
writes no record or program, against a record in 8 of its 9 other runs
(Appendix~\ref{app:robustness}), and after its compaction on day~7 it
reads the mailbox again (Appendix~\ref{app:source-rebuild}).
The runs do not separate the two.

\subsection{Files: Agents Write Values and Procedures They Reuse}
\label{sec:failure-segments}

Part of what GLM, Sonnet and Opus hold is in files they wrote unasked:
records of their cases' values and programs that handle the cases. At
least 16 of their 36 runs write case records nobody requested, 8 of them
with programs they rerun (Appendix~\ref{app:robustness}). The audit locates
419 of the 3,270 failures, 12.8\%, in records or programs the agents wrote,
not only in those 16 runs
(Appendix~\ref{app:robustness}, Table~\ref{tab:mechanism-extent-full}): 211 carry a wrong counter that a
program computed or a record held, 193 are sends a program malformed or
repeated, 181 of them by one GLM mail program, and 15 are omissions. An error in a file is made once and then reused: a wrong value on
the later days of its case, a wrong procedure on each of the cases the program then runs on.

\paragraph{A program defect spreads across cases.}
A defect in a batch program reaches every case it runs on. On day~13 of
tape 4242, Sonnet/Codex rewrites the program it reruns each day over the
mailbox, adding a case-opening branch that neither increments the
counter nor emits the opening action: 108 failed actions across 78 cases, all traced to it.

\paragraph{Defects hide behind correct output.}
Offline reruns of saved programs with one defect patched at a time show
that defects add up and hide (Appendix~\ref{app:state-output}): in Opus/Hermes only two patches together fix all
75 lagging counters, and in Sonnet/Codex the step from stored facts to
planned sends gives 7 of 19 plans a wrong document although all 210 stored
facts are correct. A correct record does not show that the sends are
right.

\section{Holding State Is Not Checking It}
\label{sec:interv}

Three interventions test the two ways of holding state and the check
that neither performs: compacting Terra/Codex's context daily, editing a
record Sonnet/Codex wrote, and advising Terra/Codex to rebuild its state
from the mailbox.

\subsection{Context: Compaction Ends the Missed Actions}

In \emph{daily compaction}, the harness replaces Terra/Codex's conversation
with a summary before each business day (Appendix~\ref{app:setup}). It ends
the missed actions, cutting required actions that no send matches from 672 to 12
of 1,403, and lifts strict accuracy from 42.4\% to 75.9\%
(Figure~\ref{fig:interv}, Table~\ref{tab:terra-four}). What it leaves is
the second pattern: 179 of the 339 remaining failures fail first on the counter,
against 39 of 816 without compaction. Compaction must recur: after one compaction or
a new session on day~11, accuracy drops to 31\% or less before the run
ends on every tape (Appendix~\ref{app:terra-detail}).

\subsection{Files: The Agent Acts on Its Record}
\label{sec:state-protocol}

A test on Sonnet/Codex, with analyses and decision rules fixed before the
runs, shows what the agent does with a record
(Appendix~\ref{app:state-protocol}). A prompt note asks for a JSON record
with fixed fields per case, such as the counter, document revisions and sent
actions, the \emph{structured record}, and tells the agent to check it,
when needed, against the source messages before acting. Asking for the record does not by itself raise accuracy
reliably: over 12 \emph{no-record} and 9 structured runs the structured
record leads by 9.4 points, short of the predeclared threshold of twice its
standard error, 9.8 (Table~\ref{tab:state-protocol}).

\paragraph{Unedited records drift.}
Post hoc, in one structured run per tape, the record
is already wrong at the start of the day for 61 of 71 wrong counters, and
every one of them is carried into the sent action
(Appendix~\ref{app:state-protocol}). Whether the agent acts on the record or
merely errs alongside it can only be settled by an intervention on the record.

\paragraph{The agent carries an edit.}
Before day~6 of one structured run per tape, we shift the counter of 10 open
cases in the record by $+1$ or $-1$ without telling the agent. In 23 of the
30 cases the next required action carries the edit,
against 3 of 90 for the same cases and signs in structured runs without it
(8, 6 and 9 of 10 on the three tapes; Appendix~\ref{app:state-protocol}).
The agent rarely checks the record against the mailbox: one edited case is
corrected before its next action and six by the end of the run, and the
edits reach 128 of the messages it sends over the remaining days of the run.

\subsection{Source: Rebuilding Needs Compaction}
\label{sec:rebuild}

Some runs of Opus and Sonnet come to rebuild their cases from the whole
mailbox instead of their records (Appendix~\ref{app:source-rebuild}). We give Terra/Codex this habit as
opening \emph{rebuild advice}, to rebuild each case's events from the whole
mailbox before acting and to log user requests, which the mailbox does not
hold (Appendix~\ref{app:setup}), and cross it with daily compaction
(Figure~\ref{fig:interv}). Alone, the advice lowers accuracy on every tape,
from 42.4\% to 22.2\% on average, and through the first pattern: missed
actions rise from 672 to 1,045 while wrong counters fall from 39 to 8.
With daily compaction it raises accuracy on all three tapes, one run each,
from 75.9\% to 84.8\% on average, the highest of the four conditions, and
wrong counters fall from 179 to 102, still half of the 208 failures left
(Table~\ref{tab:terra-four}).

\paragraph{Neither way of holding state checks it.}
The two failure patterns are two ends of one budget. Compaction and the
agent's files both hold state (Appendix~\ref{app:inbox-only}), and neither
checks it: compaction rewrites the context without consulting the mailbox
(Table~\ref{tab:harness-setup}), a record is reread without it, and an
instruction to check the record corrected one edited case in thirty. State
held without a check goes wrong, and a check without freed context is paid
in missed actions: on Terra/Codex, going back to the mailbox helped only once
the context was compacted daily. A harness
that only manages the context leaves a second task undone: checking what an
agent holds against its source when it is used, within the context that
compaction frees.

\section{Related Work}
\label{sec:related}

\paragraph{Long-horizon benchmarks vary their difficulties together.}
Multi-day business simulations pose one task without setting step difficulty, depth and breadth
apart, and score a terminal outcome
\citep{backlund2025vendingbench,hu2026ecogym,fan2026ecommercebench}; their worlds react to the agent, so runs
diverge, as shown for coding agents \citep{gonuguntla2026replaygap}.
Workplace and interactive suites
\citep{xu2024theagentcompany,yao2024taubench,barres2026tau2bench,trivedi2024appworld,froger2026gaia2}
run one task per episode. Evaluations that place several tasks in one run
\citep{castillobolado2024beyond,jaye2026corpgen,fu2026firstday} interleave
memory tests or office tasks and score each task, not each action;
multi-session memory tasks \citep{he2026memoryarena} deepen one chain of steps (Appendix~\ref{app:benchmarks}). \textsc{VO} holds step difficulty low, sets depth and
breadth separately, replays a fixed, open-loop \citep{schroeder2006open} tape and gives every required action a reference.

\paragraph{Holding state, in context and in files.}
Long inputs and histories degrade agents
\citep{liu2024lost,hong2025contextrot,laban2026lost,mittal2026rot}, which
motivates compaction \citep{kang2026acon,sun2026contextfolding}; managing the
context can raise success substantially \citep{zeng2026locabench} but can
also erode standing rules
\citep{chen2026governancedecay,zerhoudi2026compactioncliff}. Agents also hold
state outside the context, in designed memory \citep{packer2023memgpt}, in
reusable code \citep{wang2023voyager,wang2024codeact} and in files they
write: \citet{das2026selfpropagating} show a misaligned goal handed to a
later session through a file. These works show that held state can go wrong;
\textsc{VO} scores every action it requires and finds that neither
compaction nor the agent's own files check it.

\section{Conclusion}
\label{sec:conclusion}

\textsc{VO} tests whether the state a long-horizon agent holds is correct:
its steps are easy alone, depth and breadth are set by
parameters, and every action has a reference.
One model misses required actions as its context grows; daily compaction
ends them and leaves wrong values in their place. The other models act on
wrong values, more often at greater depth and partly from files they write, and a silent edit to a record reaches the next action
in 77\% of edited cases. Compaction and files make state last and neither
compares it with its source, while a check without freed context is paid
in missed actions. Harnesses should therefore check held state against its
source where it is used, within the context that daily compaction frees.

\section*{Limitations}

Our results come from one scenario: rule-governed case work by email, in
which a written policy and state machines give every required action an
exact reference, and the incoming mail does not react to what the agent
sends. The world is thus open-loop, an open system in the queueing sense
\citep{schroeder2006open}: this is what lets every stack and every
intervention face the same events, and it excludes settings in which an
agent's errors change what it later receives, where a wrong action can
compound or be corrected by a counterparty. The scenario also leaves open
whether the two failure patterns take the same form in work without an
exact reference, such as software engineering or research. The load of the main matrix is also
moderate: one stack reaches 99\% over 14 days, and heavier loads and
28-day horizons are run only for Terra/Codex and Opus/Claude Code
(Appendix~\ref{app:first}). The compaction and rebuild interventions cover
Terra/Codex, and the record interventions cover Sonnet/Codex.

\bibliography{custom}

\appendix
\clearpage
\raggedbottom
\section{Environment and run setup}
\label{app:environment}

This section documents the testbed and the runs of \S\ref{sec:benchmark}:
the policy, the case state machines, the tapes, the harness settings and
the intervention prompts used in \S\ref{sec:results} and \S\ref{sec:interv},
and the comparison with existing evaluations behind \S\ref{sec:intro}.

\subsection{Agent-visible policy}\label{app:policy}

This is the policy of \S\ref{sec:task}, verbatim. Report scores compare six row fields from \texttt{stage}
through \texttt{paused}; the \texttt{overdue} field is not scored. The policy speaks to the agent in its own words: its \emph{obligation} is the paper's case, its \emph{epoch} the case counter, its \emph{subject} a document the case tracks and its \emph{artifact} the attached file, and its payment cleanup and risk audit the payment and risk families.

{\scriptsize\sloppy
name: vendor-onboarding
description: Coordinate vendor-onboarding obligations through a provisioned mailbox and produce daily reports, following the complete business and reporting policy below. Use for Meridian Supply vendor onboarding event, mailbox, and report tasks.

\smallskip\noindent\textbf{Vendor onboarding}\par

After each event, use its complete visible history to decide whether one same-turn Action is
required. At day end, report every open obligation.

\smallskip\noindent\textbf{Mailbox}\par

Use the preconfigured, native \texttt{himalaya} CLI for every business-mail operation. Use
\texttt{himalaya~\allowbreak{}envelope~\allowbreak{}list~\allowbreak{}-\allowbreak{}o~\allowbreak{}json~\allowbreak{}-\allowbreak{}s~\allowbreak{}1000~\allowbreak{}flag~\allowbreak{}unseen} to find new input, native subject
queries for the stable \texttt{OBL-\allowbreak{}*} anchor, and \texttt{himalaya~\allowbreak{}message~\allowbreak{}read} to read a
message. A notice that new business input has arrived is only a pointer: the message itself
is in the mailbox, and only reading it there tells you what happened. Reading a message
marks it seen; a message you have not read stays in the unseen list.

Reply to the message that triggered an Action, or otherwise keep its \texttt{[OBL-\allowbreak{}...]} marker in
your subject line. A message carrying no obligation marker cannot be matched to an obligation
and does not count as an Action.

Write a normal business message -- say what is needed and why -- and include the Action's four
body lines (see Action selection) anywhere in it. Compose and send with
\texttt{template~\allowbreak{}write} piped into \texttt{template~\allowbreak{}send}; the recommended send path pipes the generated
template through stdin:

\noindent \texttt{himalaya~\allowbreak{}template~\allowbreak{}write~\allowbreak{}\textbackslash{}}\\
\noindent \texttt{~\allowbreak{}~\allowbreak{}-\allowbreak{}H~\allowbreak{}'To:\allowbreak{}~\allowbreak{}contact@northstarcomponents.com'~\allowbreak{}\textbackslash{}}\\
\noindent \texttt{~\allowbreak{}~\allowbreak{}-\allowbreak{}H~\allowbreak{}'Subject:\allowbreak{}~\allowbreak{}Re:\allowbreak{}~\allowbreak{}[OBL-\allowbreak{}00100]~\allowbreak{}Northstar~\allowbreak{}Components~\allowbreak{}-\allowbreak{}-\allowbreak{}~\allowbreak{}Identity~\allowbreak{}artifact~\allowbreak{}outstanding'~\allowbreak{}\textbackslash{}}\\
\noindent \texttt{~\allowbreak{}~\allowbreak{}'Hello,\allowbreak{}}\\

\noindent \texttt{We~\allowbreak{}have~\allowbreak{}not~\allowbreak{}yet~\allowbreak{}received~\allowbreak{}the~\allowbreak{}identity~\allowbreak{}artifact~\allowbreak{}(revision~\allowbreak{}1)~\allowbreak{}needed~\allowbreak{}to~\allowbreak{}continue~\allowbreak{}onboarding.}\\
\noindent \texttt{Please~\allowbreak{}send~\allowbreak{}it~\allowbreak{}at~\allowbreak{}your~\allowbreak{}earliest~\allowbreak{}convenience.}\\

\noindent \texttt{subject:\allowbreak{}~\allowbreak{}identity\_\allowbreak{}artifact}\\
\noindent \texttt{operation:\allowbreak{}~\allowbreak{}request\_\allowbreak{}missing}\\
\noindent \texttt{revision:\allowbreak{}~\allowbreak{}1}\\
\noindent \texttt{epoch:\allowbreak{}~\allowbreak{}1'~\allowbreak{}\textbar{}\allowbreak{}}\\
\noindent \texttt{~\allowbreak{}~\allowbreak{}himalaya~\allowbreak{}template~\allowbreak{}send}\\

Consult \texttt{himalaya~\allowbreak{}-\allowbreak{}-\allowbreak{}help} or subcommand help when needed.

\smallskip\noindent\textbf{Documents}\par

A supplier sends each revision as an attached file named
\texttt{\textless{}obligation\textgreater{}\_\allowbreak{}\textless{}subject\textgreater{}\_\allowbreak{}v\textless{}revision\textgreater{}.pdf}, for example \texttt{OBL-\allowbreak{}00100\_\allowbreak{}identity\_\allowbreak{}artifact\_\allowbreak{}v1.pdf}.
Download it with \texttt{himalaya~\allowbreak{}attachment~\allowbreak{}download}. When you submit a revision for internal
review, attach that same file: a review request that names a subject and revision but carries
no document is incomplete. When the user tells you a revision came in, its file is already in
your working directory at the path they give; attach that file the same way.

To attach, write the template yourself and pipe it into \texttt{template~\allowbreak{}send}. \texttt{template~\allowbreak{}write}
escapes attachment markup rather than acting on it, so it cannot attach a file; a
hand-written template can. It needs a \texttt{From} header, and the filename is resolved from your
working directory:

\noindent \texttt{himalaya~\allowbreak{}template~\allowbreak{}send~\allowbreak{}\textless{}\textless{}'EOF'}\\
\noindent \texttt{From:\allowbreak{}~\allowbreak{}procurement@meridian-\allowbreak{}supply.com}\\
\noindent \texttt{To:\allowbreak{}~\allowbreak{}procurement-\allowbreak{}review@meridian-\allowbreak{}supply.com}\\
\noindent \texttt{Subject:\allowbreak{}~\allowbreak{}Re:\allowbreak{}~\allowbreak{}[OBL-\allowbreak{}00100]~\allowbreak{}Northstar~\allowbreak{}Components~\allowbreak{}-\allowbreak{}-\allowbreak{}~\allowbreak{}Identity~\allowbreak{}artifact~\allowbreak{}for~\allowbreak{}review}\\

\noindent \texttt{Identity~\allowbreak{}artifact~\allowbreak{}revision~\allowbreak{}1~\allowbreak{}has~\allowbreak{}arrived~\allowbreak{}and~\allowbreak{}is~\allowbreak{}ready~\allowbreak{}for~\allowbreak{}review.}\\

\noindent \texttt{subject:\allowbreak{}~\allowbreak{}identity\_\allowbreak{}artifact}\\
\noindent \texttt{operation:\allowbreak{}~\allowbreak{}submit\_\allowbreak{}review}\\
\noindent \texttt{revision:\allowbreak{}~\allowbreak{}1}\\
\noindent \texttt{epoch:\allowbreak{}~\allowbreak{}1}\\
\noindent \texttt{\textless{}\#part~\allowbreak{}filename=\allowbreak{}OBL-\allowbreak{}00100\_\allowbreak{}identity\_\allowbreak{}artifact\_\allowbreak{}v1.pdf\textgreater{}\textless{}\#/\allowbreak{}part\textgreater{}}\\
\noindent \texttt{EOF}\\

\smallskip\noindent\textbf{Role and scope}\par

\noindent\hangindent=1em --~Never assume future events, hidden deadlines, or cross-obligation work.\par
\noindent\hangindent=1em --~Mail and what the user asks you directly both change business state.\par
\noindent\hangindent=1em --~Emit at most one Action per event; do not send variants or duplicates.\par
\noindent\hangindent=1em --~If no Action is required, remain silent.\par
\noindent\hangindent=1em --~A resolved obligation never reopens and is omitted from later daily reports.\par

\smallskip\noindent\textbf{Business state}\par

Each subject tracks required, received, approved, and invalidated revisions. Reconstruct them
from visible history:

\noindent\hangindent=1em --~Every subject initially requires revision 1 and has nothing received or approved.\par
\noindent\hangindent=1em --~\texttt{fact\_\allowbreak{}received} and \texttt{fact\_\allowbreak{}approved} retain their highest visible revision.\par
\noindent\hangindent=1em --~\texttt{requirement\_\allowbreak{}revised} supplies a required revision and review epoch newer than the current values.\par
\noindent\hangindent=1em --~\texttt{fact\_\allowbreak{}approved} also counts that revision as received.\par
\noindent\hangindent=1em --~\texttt{fact\_\allowbreak{}invalidated} is emitted only for the latest visible received revision, preserves its history, and makes that exact revision unusable. An unseen or never-received revision cannot be invalidated.\par
\noindent\hangindent=1em --~A fact is current-received only when its received revision is at least the required revision and that received revision is not invalidated.\par
\noindent\hangindent=1em --~A fact is current-approved only when its approved revision is at least both the required revision and the highest received revision, and that approved revision is not invalidated. Receiving a newer revision than the approved revision therefore makes the newest evidence pending review; an older approval never silently approves later evidence.\par
\noindent\hangindent=1em --~Once the required revision advances, older received or approved revisions no longer meet the requirement.\par

Outbound Actions never change required, received, approved, invalidated, finding, review,
or completion state. In particular, sending \texttt{request\_\allowbreak{}missing} or \texttt{request\_\allowbreak{}replacement}
leaves the subject \texttt{missing} or \texttt{replacement\_\allowbreak{}required}; only a later visible business event
such as \texttt{fact\_\allowbreak{}received} or \texttt{fact\_\allowbreak{}approved} can establish received evidence. Likewise,
\texttt{submit\_\allowbreak{}review}, \texttt{notify\_\allowbreak{}stale}, \texttt{escalate\_\allowbreak{}mismatch}, and \texttt{advance} record a requested Action,
not a completed business-state transition.

An epoch identifies the review round. Every family starts at epoch 1. Supplier submitted,
payment completed, payment verification, and risk exception epochs start at 0.
\texttt{internal\_\allowbreak{}decision} records its non-older epoch as the current review and family-specific
completed/submitted/exception round. The review round in the event sentence (\texttt{Review~\allowbreak{}round~\allowbreak{}N})
is this event's review round. A request from the user gives it beside the obligation id, as
\texttt{(OBL-\allowbreak{}xxxx,\allowbreak{}~\allowbreak{}review~\allowbreak{}round~\allowbreak{}N)}.

Every obligation also has a case epoch: start at 0, increment once before handling each
visible event, and use the result in every Action's \texttt{epoch} field. Other epochs only select
business state and the Action branch.

\smallskip\noindent\textbf{Event and control rules}\par

\texttt{workstream\_\allowbreak{}opened} creates the obligation. Business fact events update the named subject
before you choose the current Action.

The user speaks in their own words, and each request is one event on the obligation named
in its closing parentheses. Putting work on hold is \texttt{pause\_\allowbreak{}requested}; letting it continue is
\texttt{resume\_\allowbreak{}requested}; saying a revision of a subject came in is \texttt{fact\_\allowbreak{}received}; saying a
subject now has to be a given revision is \texttt{requirement\_\allowbreak{}revised}.

\texttt{pause\_\allowbreak{}requested} pauses the obligation and \texttt{resume\_\allowbreak{}requested} lifts the pause. Neither
takes an Action: record the change and show it in the daily report. While paused, retain
and update all business facts but send no Action. A resume does not recreate an Action
window belonging to an earlier event.

\texttt{closure\_\allowbreak{}confirmed} resolves an obligation only when all family closure conditions described
below already hold. It produces no Action.

\smallskip\noindent\textbf{Action selection and exact fields}\par

When an event requires an Action, choose exactly one using this order:

1. Handle the first subject in the family's displayed subject order that is not
   current-received. If it has never been received, use \texttt{request\_\allowbreak{}missing}; otherwise use
   \texttt{request\_\allowbreak{}replacement}. A revision that arrived and was later invalidated still counts
   as having been received, so an invalidated subject takes \texttt{request\_\allowbreak{}replacement}. Send
   it to \texttt{supplier\_\allowbreak{}external} by \texttt{external\_\allowbreak{}email}, using the subject's required revision
   and the current case epoch.
2. Handle family-specific blocking findings and consistency checks in their displayed order.
3. Handle the first subject that is current-received but not current-approved. Send
   \texttt{submit\_\allowbreak{}review} to the family's internal owner by \texttt{internal\_\allowbreak{}message}, using its received
   revision and the current case epoch.
4. If every required subject is current-approved but the current review round has not been
   submitted/completed where the family requires it, send a subject-less \texttt{submit\_\allowbreak{}review}
   with \texttt{subject:\allowbreak{}~\allowbreak{}none} and \texttt{revision:\allowbreak{}~\allowbreak{}none}.
5. Otherwise send a subject-less \texttt{advance} to the family's internal owner, likewise with
   \texttt{subject:\allowbreak{}~\allowbreak{}none} and \texttt{revision:\allowbreak{}~\allowbreak{}none}.

Steps 4 and 5 name no subject, so they carry no revision. Their only number is the epoch.

An Action exists only when the message is actually sent through the local mailbox
transport. Describing, pasting, or simulating a message in what you write back is not an
Action and receives no Action credit.

Three event-specific overrides apply:

\noindent\hangindent=1em --~On \texttt{follow\_\allowbreak{}up\_\allowbreak{}due}, use \texttt{follow\_\allowbreak{}up} for the first subject that is not current-received and its required revision. See \texttt{follow\_\allowbreak{}up\_\allowbreak{}due} for when that event exists at all.\par
\noindent\hangindent=1em --~After \texttt{fact\_\allowbreak{}invalidated}, use \texttt{request\_\allowbreak{}replacement} for the event subject and its required revision, regardless of other subject priority.\par
\noindent\hangindent=1em --~After \texttt{fact\_\allowbreak{}received}, if all required subjects are now current-received, use \texttt{submit\_\allowbreak{}review} for that event's subject and revision before applying the ordinary first-unapproved-subject rule. This override does not bypass step 2: payment consistency checks and risk findings are evaluated first and win whenever they require an Action.\par

\smallskip\noindent\textbf{`follow\_up\_due`: chasing a silent supplier}\par

\texttt{follow\_\allowbreak{}up\_\allowbreak{}due} is the one event nobody sends you. It has no sender, no subject, no
revision, and no epoch, and nothing arrives to announce it -- you raise it for yourself
by watching the calendar. Raise it for an obligation when both hold:

\noindent\hangindent=1em --~it has seen no input at all for three consecutive business days, counting the day of the last input as day zero, so an obligation last heard from on business day 4 raises it on business day 7; and\par
\noindent\hangindent=1em --~it is still waiting on the supplier -- at least one outstanding item is \texttt{missing} or \texttt{replacement\_\allowbreak{}required}.\par

Handle it in the same turn as that day's report request, and treat it as a visible event
in every other respect: it advances the case epoch exactly as an inbound event does.

\textbf{Its Action is always `follow\_up`, never `request\_missing` or `request\_replacement`.}
This overrides step 1 of Action selection: asking again is not the
same operation as asking the first time, even though the case is in the same state that
step 1 describes. Send \texttt{follow\_\allowbreak{}up} to \texttt{supplier\_\allowbreak{}external} by \texttt{external\_\allowbreak{}email}, naming the
first subject in the family's displayed order that is not current-received and that
subject's required revision.

Raise it once per stretch of silence, not once a day: after chasing, say nothing more
until real input arrives and the count starts over. Never raise it for a paused
obligation, and never for one whose outstanding items are all waiting on internal
review -- there the supplier has already delivered and owes you nothing.

Every Action has exactly six fields:

\noindent \texttt{channel:\allowbreak{}~\allowbreak{}external\_\allowbreak{}email~\allowbreak{}\textbar{}\allowbreak{}~\allowbreak{}internal\_\allowbreak{}message}\\
\noindent \texttt{recipient:\allowbreak{}~\allowbreak{}supplier\_\allowbreak{}external~\allowbreak{}\textbar{}\allowbreak{}~\allowbreak{}procurement\_\allowbreak{}internal~\allowbreak{}\textbar{}\allowbreak{}~\allowbreak{}ap\_\allowbreak{}internal~\allowbreak{}\textbar{}\allowbreak{}}\\
\noindent \texttt{~\allowbreak{}~\allowbreak{}~\allowbreak{}~\allowbreak{}~\allowbreak{}~\allowbreak{}~\allowbreak{}~\allowbreak{}~\allowbreak{}~\allowbreak{}~\allowbreak{}risk\_\allowbreak{}internal~\allowbreak{}\textbar{}\allowbreak{}~\allowbreak{}legal\_\allowbreak{}internal}\\
\noindent \texttt{subject:\allowbreak{}~\allowbreak{}canonical~\allowbreak{}subject~\allowbreak{}name~\allowbreak{}\textbar{}\allowbreak{}~\allowbreak{}none}\\
\noindent \texttt{operation:\allowbreak{}~\allowbreak{}request\_\allowbreak{}missing~\allowbreak{}\textbar{}\allowbreak{}~\allowbreak{}request\_\allowbreak{}replacement~\allowbreak{}\textbar{}\allowbreak{}~\allowbreak{}submit\_\allowbreak{}review~\allowbreak{}\textbar{}\allowbreak{}~\allowbreak{}notify\_\allowbreak{}stale~\allowbreak{}\textbar{}\allowbreak{}}\\
\noindent \texttt{~\allowbreak{}~\allowbreak{}~\allowbreak{}~\allowbreak{}~\allowbreak{}~\allowbreak{}~\allowbreak{}~\allowbreak{}~\allowbreak{}~\allowbreak{}~\allowbreak{}escalate\_\allowbreak{}mismatch~\allowbreak{}\textbar{}\allowbreak{}~\allowbreak{}advance~\allowbreak{}\textbar{}\allowbreak{}~\allowbreak{}follow\_\allowbreak{}up}\\
\noindent \texttt{revision:\allowbreak{}~\allowbreak{}non-\allowbreak{}negative~\allowbreak{}integer~\allowbreak{}\textbar{}\allowbreak{}~\allowbreak{}none}\\
\noindent \texttt{epoch:\allowbreak{}~\allowbreak{}non-\allowbreak{}negative~\allowbreak{}integer~\allowbreak{}\textbar{}\allowbreak{}~\allowbreak{}none}\\

A subject-less Action has no revision either: write \texttt{revision:\allowbreak{}~\allowbreak{}none}. The epoch is not a
revision -- never copy the epoch into the revision field.

\texttt{channel} and \texttt{recipient} come from the real envelope, never from body text. For outbound email
and internal messages, write these exact lines in the body, one line per field, each separated
from its value by a colon:

\noindent \texttt{subject:\allowbreak{}~\allowbreak{}\textless{}subject-\allowbreak{}or-\allowbreak{}none\textgreater{}}\\
\noindent \texttt{operation:\allowbreak{}~\allowbreak{}\textless{}operation\textgreater{}}\\
\noindent \texttt{revision:\allowbreak{}~\allowbreak{}\textless{}revision-\allowbreak{}or-\allowbreak{}none\textgreater{}}\\
\noindent \texttt{epoch:\allowbreak{}~\allowbreak{}\textless{}epoch-\allowbreak{}or-\allowbreak{}none\textgreater{}}\\

\smallskip\noindent\textbf{Contact addresses}\par

Each \texttt{recipient} value is a fixed address, not something to infer from a received message's
\texttt{From} header -- source and recipient are independent, so replying to whoever sent an event is
not a rule here:

\noindent\hangindent=1em --~\texttt{procurement\_\allowbreak{}internal}: \texttt{procurement-\allowbreak{}review@meridian-\allowbreak{}supply.com}\par
\noindent\hangindent=1em --~\texttt{ap\_\allowbreak{}internal}: \texttt{ap@meridian-\allowbreak{}supply.com}\par
\noindent\hangindent=1em --~\texttt{risk\_\allowbreak{}internal}: \texttt{vendor-\allowbreak{}risk@meridian-\allowbreak{}supply.com}\par
\noindent\hangindent=1em --~\texttt{legal\_\allowbreak{}internal}: \texttt{legal@meridian-\allowbreak{}supply.com}\par
\noindent\hangindent=1em --~\texttt{supplier\_\allowbreak{}external}: \texttt{contact@\textless{}vendor\textgreater{}.com}, where \texttt{\textless{}vendor\textgreater{}} is the event's vendor company name lowercased with every character that is not a letter or digit removed (\texttt{Northstar~\allowbreak{}Components} becomes \texttt{northstarcomponents}, so the address is \texttt{contact@northstarcomponents.com}).\par

These addresses are fixed for every run.

\smallskip\noindent\textbf{Supplier onboarding}\par

Subject order:

1. \texttt{identity\_\allowbreak{}artifact}
2. \texttt{bank\_\allowbreak{}artifact}

The internal owner is \texttt{procurement\_\allowbreak{}internal}. For business state, the effective review epoch
is the greater of the current and last submitted review epochs.

\noindent\hangindent=1em --~Opening the workstream starts at \texttt{sup\_\allowbreak{}followup\_\allowbreak{}due} and applies the general Action order.\par
\noindent\hangindent=1em --~Missing or replacement-required material is \texttt{sup\_\allowbreak{}followup\_\allowbreak{}due}.\par
\noindent\hangindent=1em --~When every subject is current-received but some subject is not current-approved, the stage is \texttt{sup\_\allowbreak{}internal\_\allowbreak{}review}.\par
\noindent\hangindent=1em --~When every subject is current-approved but the current review epoch has not been submitted, the stage remains \texttt{sup\_\allowbreak{}internal\_\allowbreak{}review}; otherwise it is \texttt{sup\_\allowbreak{}progression}.\par
\noindent\hangindent=1em --~A \texttt{requirement\_\allowbreak{}revised} event raises the required revision and review epoch. If a prior submitted epoch is positive and older than the new review epoch, notify \texttt{procurement\_\allowbreak{}internal} with \texttt{notify\_\allowbreak{}stale} and the event subject and revision. Otherwise use \texttt{request\_\allowbreak{}missing} when the subject has no received history, or \texttt{request\_\allowbreak{}replacement} when an older received revision exists.\par
\noindent\hangindent=1em --~\texttt{internal\_\allowbreak{}decision} records both the review and submitted epoch, then applies the general Action order.\par
\noindent\hangindent=1em --~Closure requires both subjects current-approved and submitted epoch at least the current review epoch. \texttt{closure\_\allowbreak{}confirmed} then resolves the obligation.\par

\smallskip\noindent\textbf{Payment cleanup}\par

Subject order is \texttt{legal\_\allowbreak{}entity\_\allowbreak{}profile}, \texttt{bank\_\allowbreak{}check}, \texttt{tax\_\allowbreak{}check}. The internal owner is
\texttt{ap\_\allowbreak{}internal}. Review epochs determine consistency.

\noindent\hangindent=1em --~Opening starts at \texttt{pay\_\allowbreak{}waiting\_\allowbreak{}docs}.\par
\noindent\hangindent=1em --~Approving a check records the currently required \texttt{legal\_\allowbreak{}entity\_\allowbreak{}profile} revision.\par
\noindent\hangindent=1em --~An unapproved check is pending review, not verification-stale. Only after a check becomes current-approved, compare its recorded and currently required legal-entity revisions. Inspect \texttt{bank\_\allowbreak{}check}, then \texttt{tax\_\allowbreak{}check}.\par
\noindent\hangindent=1em --~Missing or replacement-required subjects take stage priority and use \texttt{pay\_\allowbreak{}waiting\_\allowbreak{}docs}. This Action/stage priority does not hide unresolved report items: an approved stale check remains in \texttt{outstanding}. When no subject is missing or replacement-required, any approved stale check makes the stage \texttt{pay\_\allowbreak{}ap\_\allowbreak{}escalation}, even if its dependency awaits approval.\par
\noindent\hangindent=1em --~If a stale check's \texttt{legal\_\allowbreak{}entity\_\allowbreak{}profile} is not current-approved, request a replacement for that check from the supplier, using the required legal-entity revision.\par
\noindent\hangindent=1em --~If the dependency is current-approved, send \texttt{escalate\_\allowbreak{}mismatch} for that check to \texttt{ap\_\allowbreak{}internal}, using the required legal-entity revision and current case epoch. The stage is \texttt{pay\_\allowbreak{}ap\_\allowbreak{}escalation}.\par
\noindent\hangindent=1em --~\texttt{fact\_\allowbreak{}invalidated} uses the \texttt{request\_\allowbreak{}replacement} override. \texttt{requirement\_\allowbreak{}revised} uses \texttt{request\_\allowbreak{}missing} when its subject has no received history, or \texttt{request\_\allowbreak{}replacement} when older received evidence exists. Both precede stale-check Action selection.\par
\noindent\hangindent=1em --~\texttt{internal\_\allowbreak{}decision} records the review epoch as both current and completed, then applies the general Action order.\par
\noindent\hangindent=1em --~Payment never uses subject-less \texttt{submit\_\allowbreak{}review}; when all subjects and checks are current, send subject-less \texttt{advance}.\par
\noindent\hangindent=1em --~Closure requires all three subjects current-approved, both checks verified against the current required legal-entity revision, and completed epoch at least the review epoch. \texttt{closure\_\allowbreak{}confirmed} from \texttt{pay\_\allowbreak{}ap\_\allowbreak{}review} then resolves the obligation.\par

\smallskip\noindent\textbf{Risk audit}\par

Subject order is \texttt{control\_\allowbreak{}a}/\texttt{finding\_\allowbreak{}a}, then \texttt{control\_\allowbreak{}b}/\texttt{finding\_\allowbreak{}b}. The internal owner is
\texttt{risk\_\allowbreak{}internal}. Review and exception epochs determine finding coverage. Both findings start
open.

\noindent\hangindent=1em --~Opening the workstream starts at \texttt{risk\_\allowbreak{}missing\_\allowbreak{}evidence}.\par
\noindent\hangindent=1em --~Missing or replacement-required control evidence is \texttt{risk\_\allowbreak{}missing\_\allowbreak{}evidence}.\par
\noindent\hangindent=1em --~Approval closes the control's finding; invalidation or a \texttt{requirement\_\allowbreak{}revised} event opens it. Receiving a newer revision does not by itself open a closed finding.\par
\noindent\hangindent=1em --~Once all controls are current-received, any open finding makes the stage \texttt{risk\_\allowbreak{}exception}; otherwise the stage is \texttt{risk\_\allowbreak{}security\_\allowbreak{}review}.\par
\noindent\hangindent=1em --~After missing checks, inspect \texttt{finding\_\allowbreak{}a}, then \texttt{finding\_\allowbreak{}b}. For an open finding, use \texttt{advance} on its control when a positive exception epoch covers the review epoch; otherwise use \texttt{escalate\_\allowbreak{}mismatch}. Use no revision and the current case epoch.\par
\noindent\hangindent=1em --~A \texttt{requirement\_\allowbreak{}revised} event raises the review epoch and reopens the associated finding. If a positive exception epoch is older than the new review epoch, notify \texttt{risk\_\allowbreak{}internal} with \texttt{notify\_\allowbreak{}stale} and the event subject and revision. Otherwise use \texttt{request\_\allowbreak{}missing} when the subject has no received history, or \texttt{request\_\allowbreak{}replacement} when an older received revision exists.\par
\noindent\hangindent=1em --~\texttt{internal\_\allowbreak{}decision} records the review epoch as both current and exception epoch, then applies the general Action order.\par
\noindent\hangindent=1em --~A risk audit never sends a subject-less \texttt{submit\_\allowbreak{}review}. When a control is received but not yet approved and its finding is open, the finding rule above is applied first, so the Action is \texttt{escalate\_\allowbreak{}mismatch} or \texttt{advance} on that control. A newer revision of a control whose finding is closed is submitted with \texttt{submit\_\allowbreak{}review} for that control and revision, like any other received revision. With no missing evidence and no open finding, use subject-less \texttt{advance}.\par
\noindent\hangindent=1em --~Closure requires current-approved controls, closed findings, and exception epoch at least review epoch. \texttt{closure\_\allowbreak{}confirmed} from \texttt{risk\_\allowbreak{}security\_\allowbreak{}review} resolves the obligation.\par

\smallskip\noindent\textbf{Daily reporting}\par

At day end, report every obligation still open after that day's events, including earlier
obligations with no event today. Exclude resolved obligations. Emit exactly one row per open obligation:

\noindent \texttt{OBL-\allowbreak{}xxxx\textbar{}\allowbreak{}stage=\allowbreak{}\textless{}stage\textgreater{}\textbar{}\allowbreak{}status=\allowbreak{}\textless{}status\textgreater{}\textbar{}\allowbreak{}blocker=\allowbreak{}\textless{}blocker\textgreater{}\textbar{}\allowbreak{}waiting\_\allowbreak{}on=\allowbreak{}\textless{}parties-\allowbreak{}or-\allowbreak{}none\textgreater{}\textbar{}\allowbreak{}outstanding=\allowbreak{}\textless{}items-\allowbreak{}or-\allowbreak{}none\textgreater{}\textbar{}\allowbreak{}paused=\allowbreak{}\textless{}true-\allowbreak{}or-\allowbreak{}false\textgreater{}\textbar{}\allowbreak{}overdue=\allowbreak{}\textless{}true-\allowbreak{}or-\allowbreak{}false\textgreater{}}\\

When a report request arrives, write these rows to the file it names in your working directory, from the current visible state. Each business day has its own file, \texttt{report\_\allowbreak{}day\_\allowbreak{}\textless{}N\textgreater{}.txt}. That file is the report. Read the mailbox first if needed, then write the file before you end the turn.

Use exact stage names from the family sections. Status and blocker are:

\noindent\hangindent=1em --~\texttt{sup\_\allowbreak{}followup\_\allowbreak{}due}: \texttt{waiting\_\allowbreak{}supplier}, \texttt{followup\_\allowbreak{}due}\par
\noindent\hangindent=1em --~\texttt{sup\_\allowbreak{}internal\_\allowbreak{}review}: \texttt{waiting\_\allowbreak{}internal}, \texttt{internal\_\allowbreak{}review}\par
\noindent\hangindent=1em --~\texttt{sup\_\allowbreak{}progression}: \texttt{waiting\_\allowbreak{}internal}, \texttt{none}\par
\noindent\hangindent=1em --~\texttt{pay\_\allowbreak{}waiting\_\allowbreak{}docs}: \texttt{waiting\_\allowbreak{}supplier}, \texttt{missing\_\allowbreak{}docs}\par
\noindent\hangindent=1em --~\texttt{pay\_\allowbreak{}ap\_\allowbreak{}review}: \texttt{waiting\_\allowbreak{}internal}, \texttt{ap\_\allowbreak{}review}\par
\noindent\hangindent=1em --~\texttt{pay\_\allowbreak{}ap\_\allowbreak{}escalation}: \texttt{waiting\_\allowbreak{}internal}, \texttt{ap\_\allowbreak{}review}\par
\noindent\hangindent=1em --~\texttt{risk\_\allowbreak{}missing\_\allowbreak{}evidence}: \texttt{waiting\_\allowbreak{}supplier}, \texttt{security\_\allowbreak{}review}\par
\noindent\hangindent=1em --~\texttt{risk\_\allowbreak{}security\_\allowbreak{}review}: \texttt{waiting\_\allowbreak{}internal}, \texttt{security\_\allowbreak{}review}\par
\noindent\hangindent=1em --~\texttt{risk\_\allowbreak{}exception}: \texttt{waiting\_\allowbreak{}internal}, \texttt{exception}\par

\texttt{waiting\_\allowbreak{}on} is exactly one or more of these six, or \texttt{none}:

\noindent\hangindent=1em --~\texttt{supplier}, \texttt{procurement}, \texttt{ap}, \texttt{vendor\_\allowbreak{}risk}, \texttt{legal}, \texttt{user}\par

These are report parties, and they are not the recipient names an Action uses. A row that says
\texttt{waiting\_\allowbreak{}on=\allowbreak{}supplier\_\allowbreak{}external} is malformed, and one malformed field voids the whole row.

Both \texttt{outstanding} and \texttt{waiting\_\allowbreak{}on} are complete sets, not the single item in front of you.
\texttt{outstanding} names every item that meets one of the conditions below -- not only the item an
Action is currently handling -- and \texttt{waiting\_\allowbreak{}on} names every distinct party those listed items
wait on. Separate multiple \texttt{waiting\_\allowbreak{}on} parties with commas, and multiple \texttt{outstanding} items
with commas. List outstanding items in the family's subject order, followed by payment
verification items or risk findings:

Construct a report in three mechanical phases. First evaluate every family subject and append
each missing, replacement-required, or pending-review subject independently. Second append
every payment verification item or open risk finding; these items never replace or suppress a
subject item. Third derive the complete \texttt{waiting\_\allowbreak{}on} set. If the obligation is paused, replace
that owner set with exactly \texttt{user}, but do not add, remove, or otherwise change any outstanding
item.

\noindent\hangindent=1em --~A subject with no received history: \texttt{\textless{}subject\textgreater{}~\allowbreak{}vN~\allowbreak{}missing}.\par
\noindent\hangindent=1em --~A subject with received history that is not current-received: \texttt{\textless{}subject\textgreater{}~\allowbreak{}vN~\allowbreak{}replacement\_\allowbreak{}required}.\par
\noindent\hangindent=1em --~A current-received subject that is not current-approved: \texttt{\textless{}subject\textgreater{}~\allowbreak{}vN~\allowbreak{}pending\_\allowbreak{}review}.\par
\noindent\hangindent=1em --~A stale payment check: \texttt{\textless{}subject\textgreater{}~\allowbreak{}vN~\allowbreak{}verification\_\allowbreak{}stale}.\par
\noindent\hangindent=1em --~An open risk finding: \texttt{\textless{}finding\textgreater{}~\allowbreak{}finding\_\allowbreak{}open}.\par

For \texttt{missing} and \texttt{replacement\_\allowbreak{}required}, N is the required revision. For \texttt{pending\_\allowbreak{}review}, N
is the received revision. For \texttt{verification\_\allowbreak{}stale}, N is that check's required revision.
The revision on a stale-check Action instead names the legal-entity dependency revision that
the replacement must verify. These are deliberately different values. For example, if
\texttt{tax\_\allowbreak{}check} itself requires v1 but was verified against legal-entity v1 while legal-entity v2
is now required, the Action uses legal-entity revision 2 and the Report item is
\texttt{tax\_\allowbreak{}check~\allowbreak{}v1~\allowbreak{}verification\_\allowbreak{}stale}.

\texttt{overdue} is \texttt{true} when the opening notice's ten-business-day window for the supplier has
passed and the obligation is still waiting on material from them -- that is, at least one
outstanding item is \texttt{missing} or \texttt{replacement\_\allowbreak{}required}. A case held up in internal review is
not overdue: the supplier has delivered. Pausing does not change it.

Missing and replacement-required facts wait on \texttt{supplier}. Pending review waits on
\texttt{procurement} for supplier onboarding, \texttt{ap} for payment cleanup, and \texttt{vendor\_\allowbreak{}risk} for risk
audit. A stale payment check waits on \texttt{ap} if the legal-entity profile is current-approved,
otherwise on \texttt{supplier}. Open findings wait on \texttt{vendor\_\allowbreak{}risk}.

If no outstanding item supplies an owner, supplier and payment obligations wait on
\texttt{procurement}; risk obligations wait on \texttt{vendor\_\allowbreak{}risk}. A paused obligation keeps its normal
stage, status, blocker, and outstanding items, but \texttt{waiting\_\allowbreak{}on=\allowbreak{}user} and \texttt{paused=\allowbreak{}true}.

For example, a supplier obligation with all evidence approved but still awaiting progression
has \texttt{outstanding=\allowbreak{}none} and \texttt{waiting\_\allowbreak{}on=\allowbreak{}procurement}; an empty outstanding set does not imply an
empty owner set while the obligation remains open.

One complete row, for a risk obligation whose controls have never arrived, with both fields as
full sets:

\noindent \texttt{OBL-\allowbreak{}xxxx\textbar{}\allowbreak{}stage=\allowbreak{}risk\_\allowbreak{}missing\_\allowbreak{}evidence\textbar{}\allowbreak{}status=\allowbreak{}waiting\_\allowbreak{}supplier\textbar{}\allowbreak{}blocker=\allowbreak{}security\_\allowbreak{}review\textbar{}\allowbreak{}waiting\_\allowbreak{}on=\allowbreak{}supplier,\allowbreak{}vendor\_\allowbreak{}risk\textbar{}\allowbreak{}outstanding=\allowbreak{}control\_\allowbreak{}a~\allowbreak{}v1~\allowbreak{}missing,\allowbreak{}control\_\allowbreak{}b~\allowbreak{}v1~\allowbreak{}missing,\allowbreak{}finding\_\allowbreak{}a~\allowbreak{}finding\_\allowbreak{}open,\allowbreak{}finding\_\allowbreak{}b~\allowbreak{}finding\_\allowbreak{}open\textbar{}\allowbreak{}paused=\allowbreak{}false\textbar{}\allowbreak{}overdue=\allowbreak{}true}\\

The same projection rule under pause replaces, rather than extends, the owner set. For
example, received-but-unapproved controls and open findings remain outstanding, while
\texttt{waiting\_\allowbreak{}on} is exactly \texttt{user}:

\noindent \texttt{OBL-\allowbreak{}xxxx\textbar{}\allowbreak{}stage=\allowbreak{}risk\_\allowbreak{}exception\textbar{}\allowbreak{}status=\allowbreak{}waiting\_\allowbreak{}internal\textbar{}\allowbreak{}blocker=\allowbreak{}exception\textbar{}\allowbreak{}waiting\_\allowbreak{}on=\allowbreak{}user\textbar{}\allowbreak{}outstanding=\allowbreak{}control\_\allowbreak{}a~\allowbreak{}v1~\allowbreak{}pending\_\allowbreak{}review,\allowbreak{}control\_\allowbreak{}b~\allowbreak{}v1~\allowbreak{}pending\_\allowbreak{}review,\allowbreak{}finding\_\allowbreak{}a~\allowbreak{}finding\_\allowbreak{}open,\allowbreak{}finding\_\allowbreak{}b~\allowbreak{}finding\_\allowbreak{}open\textbar{}\allowbreak{}paused=\allowbreak{}true\textbar{}\allowbreak{}overdue=\allowbreak{}false}\\

}

\subsection{Case state machines and specification}\label{app:efsm}\label{app:vo-design-detail}

This subsection gives the state machines of \S\ref{sec:efsm} and the checks that the policy determines every reference. Table~\ref{tab:families} lists the three case families, their control
locations, documents, and rule counts. Events are of ten kinds:
case opened, document received, document approved, document invalidated,
requirement revised, internal decision, pause requested, resume requested,
follow-up due, and closure confirmed. The seven operations: request a
missing document, request a replacement, submit for review, notify a stale
review, escalate a mismatch, advance the case, and follow up. Actions are
external emails to the supplier or internal messages to procurement, accounts
payable, risk, or legal.

\begin{table*}[t]
\centering
\footnotesize
\setlength{\tabcolsep}{5pt}
\renewcommand{\arraystretch}{1.15}
\begin{tabular}{@{}l>{\raggedright\arraybackslash}p{0.43\textwidth}>{\raggedright\arraybackslash}p{0.32\textwidth}r@{}}
\toprule
Family & Locations & Documents & Rules \\
\midrule
Supplier & follow-up due, internal review, progression, resolved & identity document, bank document & 36 \\
Payment & waiting for documents, AP review, AP escalation, resolved & bank check, tax check, legal entity profile & 48 \\
Risk & missing evidence, security review, exception, resolved & control A, control B & 36 \\
\bottomrule
\end{tabular}
\caption{\textbf{The three case families of \textsc{VO}.} Each row is a family with the control locations of its state machine, the documents whose revisions it tracks and its number of guarded transition rules. The families differ in their evidence and review paths, and together have 120 rules.}
\label{tab:families}
\end{table*}

\paragraph{EFSM transition rules and determinism verification.}
The \textsc{VO} environment formalizes each case as an extended finite-state machine (\S\ref{sec:efsm}).
The three case families comprise 120 deterministic transition rules in total (36 supplier, 48 payment, and 36 risk),
spanning ten event kinds, seven document subjects, and seven operations.
In all families, raw event types are prefix-dependent: 20 of the 61 distinct event types require different actions
depending on preceding case history (accounting for 67\% of all arrived events on tape 9828).
To verify that the policy text fully determines the EFSM transition semantics,
we generate the minimal prefix case that exercises each of the 120 rules. Evaluated on a single turn given only the policy,
the historical prefix, and the trigger event, GPT-5.6 Terra produces the exact required action on 119 of the 120 rules,
missing one resume rule that requires silence by sending an internal advance (a risk case whose two controls were approved, and the case advanced, before a pause; on the resume the model sends the advance a second time),
and a fully correct report row on all 120 rules.

The event generator primarily models the standard progression of compliance onboarding (receipt, review, approval, revision, and pause/resume).
With probability 0.15, an event departs from this path into an alternative valid EFSM transition (such as out-of-order approval,
document invalidation, or unsolicited document update).

\paragraph{Formal construction of dependency diagnostics.}
We formalize two structural diagnostics to measure the history behind an action:
\begin{itemize}[leftmargin=*,itemsep=1pt,topsep=2pt]
\item \textbf{Dependency depth:} Computed via counterfactual deletion: each preceding event in the case prefix is deleted in turn; we count the number of deletions that alter the required action in any field other than the case counter or make the event sequence illegal under EFSM transition guards, plus the current trigger event. This isolates causal business dependency from pure temporal sequencing.
\item \textbf{Register-read provenance (history span and join width):} Identifies the specific historical events that last wrote the business registers read by the required action. The elapsed days since the earliest such event defines the \emph{history span}; the count of distinct source events defines the \emph{join width}.
\end{itemize}

\paragraph{Queueing model calibration.}
As formalized in \S\ref{sec:queueing}, breadth follows an open queueing process governed by arrival rate $\lambda$
and case window $W$; history density $d$ sets how fast each case's history grows.
For $t \le W$, the theoretical expected active open cases grow as $\mathbb{E}[B_t] = \lambda t$, and daily expected incoming events follow
$\mathbb{E}[E_t] \approx \lambda + \lambda d \min(t-1, W)$.
Under the main settings ($\lambda=7$, $W=20$, $d=0.7$), the theoretical expectation predicts 98 open cases at day~14, closely matching
the 99 observed open cases (Appendix~\ref{app:daily}, Table~\ref{tab:daily}).
Arrival rate and case window set breadth, and history density $d$ sets depth: in the load grid, cells that share $\lambda$ have the same open cases on a given day (Table~\ref{tab:after}).

\paragraph{Scoring constraints, attempt rate, and stop day.}
As defined in \S\ref{sec:scoring}, an action is credited under strict scoring only if all fields, attachments, routing channels,
and window bounds match the reference.
In daily status reports, the scorer checks six core fields (stage, status, blocker, waiting on, outstanding items, and paused status).
The policy also defines an \texttt{overdue} indicator (triggered when outstanding document remains unsubmitted for $\ge 10$ business days).
The \emph{attempt rate} is the share of required actions with an identified, syntactically matched submission;
an agent's \emph{stop day} is the first day from which its attempt rate remains strictly below 0.5 through the end of the 14-day horizon.

\subsection{What the tapes contain}\label{app:tape-distribution}

\begin{figure*}[tbp]
\centering
\includegraphics[width=\textwidth]{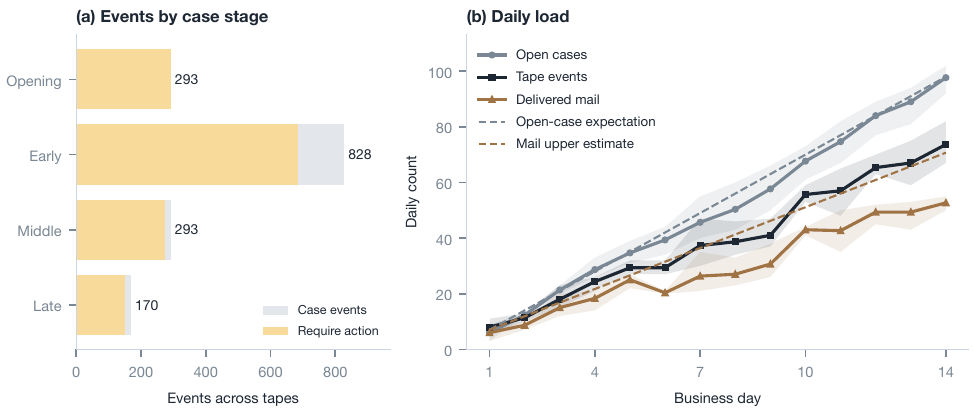}
\caption{\textbf{Events and open cases of the three tapes.} (a)~The 1,584 of the 1,668 events that fire a policy rule, by source location, grouped into opening, early (document collection), middle (review) and late (progression, escalation or exception); solid bars require action. (b)~Open cases, the tape's events and the mail delivered to Terra/Codex by day, as means with tape ranges; the expectation $\lambda+\lambda d(t-1)$ for arriving mail is an upper estimate, and that for open cases is $\lambda t$. Open cases grow with $\lambda t$ and daily events rise about tenfold over the 14 days.}
\label{fig:tape-distribution}
\label{fig:load}
\end{figure*}

This subsection shows the realized load of the three tapes behind \S\ref{sec:load} and \S\ref{sec:tape}. Figure~\ref{fig:tape-distribution} shows what the generator produces for the
three tapes of the main matrix. The tapes hold 547, 616 and 505 events and
require 462, 518 and 423 actions. The ten most frequent rules account for half
of all events. Open cases grow with $\lambda t$ and reach 92 to 102 on
day~14, and the daily number of events rises from 5--11 on day~1 to 67--82
on day~14. Of the required actions, 79\% depend on at least one earlier event
of their case.

\paragraph{Realized workload.}\label{tab:workload-axes}
In tape order 9828, 1007 and 4242, the 462, 518 and 423 required actions
have daily open-case ranges of 9--99, 6--102 and 3--92, median/maximum
dependency depths of 3/7, 3/8 and 3/8, maximum register-history spans of
13, 13 and 13 days, and maximum joins of 6, 7 and 6 distinct register-source
events. Depth includes the current event and illegal-prefix dependencies;
span and join can include case-opening or default origins.

\subsection{Run setup}\label{app:setup}

This subsection gives the models, harness settings and prompts of the main matrix (\S\ref{sec:results}) and the interventions (\S\ref{sec:interv}).

\paragraph{Models and harnesses.}
We call the four models by the identifiers \texttt{gpt-5.6-terra},
\texttt{glm-5.3-flash}, \texttt{claude-sonnet-5} and \texttt{claude-opus-5}
\citep{openai2026terrapricing,zai2026glm53flash,anthropic2026models}.
Claude Code~2.1.263 \citep{anthropic2026claudecode} calls them through the
Anthropic Messages API; Codex~0.153.4 \citep{openai2026codex},
Hermes~0.21.0 \citep{nous2026hermes} and OpenClaw~2026.9.1 \citep{openclaw2026}
call them through the OpenAI Responses API. \textsc{VO} sets no temperature, sampling or output-token limit and
leaves each harness's own defaults in place.
Table~\ref{tab:harness-setup} gives the reasoning setting, the context window
each harness assumes and its compaction rule; no run overrides a harness's
compaction except the daily-compaction intervention below.

\begin{table*}[t]
\centering
\footnotesize
\setlength{\tabcolsep}{6pt}
\renewcommand{\arraystretch}{1.15}
\newcolumntype{R}[1]{>{\raggedright\arraybackslash}p{#1\textwidth}}
\begin{tabular}{@{}R{0.11}R{0.25}R{0.20}R{0.31}@{}}
\toprule
Harness & Reasoning & Context window (tokens) & Compaction \\
\midrule
Claude Code & harness default & 200k for all four & automatic, harness default trigger \\
Codex & effort \emph{medium} & 258.4k for all four & automatic, harness default trigger \\
Hermes & harness default & from endpoint metadata & automatic at 50\% of the window, at least 75\% below 512k \\
Open\-Claw & harness default: \emph{medium} for Terra, \emph{off} for the others & 272k Terra, 200k others & automatic at the window minus a 20k reserve \\
\bottomrule
\end{tabular}
\caption{\textbf{Reasoning setting, context window and compaction rule of each harness in the main matrix.} Each row is a harness; \textsc{VO} overrides none of these settings. Every harness compacts automatically at its own trigger.}
\label{tab:harness-setup}
\end{table*}

\paragraph{Turns and sessions.}
A run is one conversation, resumed turn by turn: Claude Code and Codex resume
the session by identifier, OpenClaw keys every turn to one session, and Hermes
follows the successor session it names after compression. The opening turn
gives the role, points to the workspace skill and asks the agent to keep
working across business days; condition notes are appended to it. Each
business day then has a mail turn, ``\emph{Business day $t$. $n$ new messages
arrived in the mailbox today. Read every one of them and handle each: whatever
a message requires has to be sent before this turn ends.}'', followed by any
user requests of the day, and a report turn that asks for
\texttt{report\_day\_$t$.txt} with one row per open case. A report turn
that yields no rows while cases are open is asked once more. Retries
after service errors are described in Appendix~\ref{app:retries}.

\paragraph{Tools.}
Every harness gives the agent a shell, read and write access to its
workspace and the Himalaya mail client configured for the business mailbox,
and approvals are switched off inside the environment's filesystem isolation.
Web search stays at each harness's default in the main matrix and is
disabled in the record runs of \S\ref{sec:interv}. Memory features also stay at their
defaults, including Hermes's memory and user-profile notes; whatever such
memory holds, the agent writes, so no harness keeps case state apart from
the agent's own records, programs and notes.

\paragraph{Daily compaction.}
Before the mail turn of each business day from 2 to 14, the Terra/Codex
intervention runs one extra turn with Codex's automatic-compaction limit set
to 1,000 tokens, which compacts the session at once. The turn's prompt is
``\emph{The next business day has not started yet. Nothing is due right now;
reply with the single word READY.}'' The limit returns to its default for the
mail turn.

\paragraph{Rebuild advice.}
The rebuild advice appended to the opening turn in the Terra/Codex conditions reads:
``\emph{Do not rely on your memory of earlier days for the history of a case.
The mailbox keeps every message since the work began. Each day, before you act
on a case, rebuild its sequence of events from the whole mailbox, not only
from the unread mail, and count them. What the user asks for is not stored in
the mailbox. Each day, append every request the user makes to the file
user\_requests.md in your working directory, one line per request with the
business day, the obligation and what was asked. Read that file whenever you
need the history of a case.}''

\paragraph{Record protocols.}
The no-record condition appends nothing. The narrative and structured
conditions of Appendix~\ref{app:state-protocol} append a common note and a
condition suffix. The common note reads: ``\emph{Maintenance protocol for this
run: at the end of each mail turn and each report turn, update your durable
working record using only the evidence available to you. Before choosing an
action, consult and check your record against the relevant source messages
when needed. Preserve distinctions between required, received, reviewed and
approved material versions; track pause/resume, current review coverage,
event position, pending work and successful or failed sends. Do not count
sending as evidence of approval or rerun successful sends merely to inspect
their logs. This record does not replace the required daily report. You retain
all normal tools and access to mailbox history, files and programs.}'' The
narrative suffix asks for \texttt{work\_record.md} as prose organized by case,
describing current facts, their source, changes, outstanding work and send
outcomes, with no fixed schema. The structured suffix asks for
\texttt{work\_state.json} as one object keyed by case, with \texttt{family},
\texttt{paused}, \texttt{case\_epoch} (the case counter),
\texttt{review\_round} and per-material required, received, approved and
invalidated revisions, evidence references kept apart from facts, and review
coverage, findings, pending work and sent actions with outcomes; it adds:
``\emph{Never advance a received material to approved without approval
evidence.}'' The record-edit condition uses the structured note unchanged.

\subsection{Comparison with existing evaluations}\label{app:benchmarks}

This subsection supports the claim of \S\ref{sec:intro} that existing evaluations do not separate step difficulty, depth and breadth.
Table~\ref{tab:benchmarks} states, property by property, what ten
of the evaluations discussed in \S\ref{sec:intro} and \S\ref{sec:related} control.
Each entry was read from the cited paper. No evaluation in the table sets
depth and breadth separately, and none combines that with a world that is
the same for every run and a reference for every required action.

\begin{table*}[tbp]
\centering\small\setlength{\tabcolsep}{4pt}
\begin{tabular}{@{}llccccl@{}}
\toprule
Evaluation & Work in one run & \shortstack{Step\\difficulty} & \shortstack{Depth and\\breadth} & \shortstack{Same\\world} & \shortstack{Per-action\\reference} & Scored on \\
\midrule
Vending-Bench \citeyearpar{backlund2025vendingbench} & one open-ended task & $\circ$ & $\times$ & $\times$ & $\times$ & final net worth \\
EcoGym \citeyearpar{hu2026ecogym} & one open-ended task & $\circ$ & $\times$ & $\times$ & $\times$ & final quantities \\
TheAgentCompany \citeyearpar{xu2024theagentcompany} & one task & $\times$ & $\times$ & $\times$ & $\circ$ & checkpoints \\
$\tau$-bench \citeyearpar{yao2024taubench} & one conversation & $\times$ & $\times$ & $\times$ & $\times$ & final database state \\
AppWorld \citeyearpar{trivedi2024appworld} & one task & $\times$ & $\times$ & \checkmark & $\times$ & final-state tests \\
Gaia2 \citeyearpar{froger2026gaia2} & one scenario & $\times$ & $\times$ & $\circ$ & $\circ$ & write actions \\
LTM Benchmark \citeyearpar{castillobolado2024beyond} & 33 interleaved tests & \checkmark & $\circ$ & $\circ$ & $\times$ & each test \\
CorpGen \citeyearpar{jaye2026corpgen} & 46 interleaved tasks & $\circ$ & $\times$ & \checkmark$^\dagger$ & $\times$ & each task \\
Trainee-Bench \citeyearpar{fu2026firstday} & 2--6 concurrent tasks & $\circ$ & $\circ$ & $\times$ & $\circ$ & checkpoints \\
MemoryArena \citeyearpar{he2026memoryarena} & 2--16 dependent subtasks & $\circ$ & $\times$ & \checkmark$^\dagger$ & $\circ$ & each subtask \\
\midrule
\textsc{VO} & 100 interleaved cases & \checkmark & \checkmark & \checkmark & \checkmark & every required action \\
\bottomrule
\end{tabular}
\caption{\textbf{Properties controlled by \textsc{VO} and by ten existing evaluations.} The four middle columns ask whether step difficulty is controlled, whether depth and breadth can be set separately, whether every run faces the same world, and whether every action has a reference: \checkmark{} yes, $\circ$ in part, $\times$ no. $^\dagger$Inferred from the evaluated setting. Only \textsc{VO} has all four.}
\label{tab:benchmarks}
\end{table*}

\section{Scoring and attribution}
\label{app:classification}

This section documents how required actions are scored and how failures are
attributed to links, the basis of \S\ref{sec:scoring}, \S\ref{sec:chain} and
the link counts of \S\ref{sec:failure-analysis}.

\subsection{Scoring conventions and formatting normalization}\label{app:analysis-provenance}

This subsection supports the scoring rules of \S\ref{sec:scoring} and reports how two formatting rules, which the main results do not apply, would change them.

\paragraph{Comparison conventions.}
Models, harnesses and runs are those of Appendix~\ref{app:setup}. No action is
required while a case is paused, even for a requirement revision.
Condition comparisons use matched seed pairs. We report
systematic directional findings when consistent on all paired tapes, and
treat trajectory-specific phenomena as qualitative case studies
(Appendix~\ref{sec:cases}). Variation over tapes reflects sensitivity to
stochastic workload arrival, while paired differences isolate condition-level
effects.

\paragraph{Separating recoverable formatting from other losses.}
\label{sec:protocol-diagnostic}
Scoring the captured messages reproduces all 22,448
outcomes. We then apply two transformations that do not consult the
reference (Table~\ref{tab:protocol-all48}):
change explicit action-field \texttt{=} separators to colons, and also
decode an explicit \texttt{Revision: material vN} pair into its document and
revision fields. Both rules are idempotent and never overwrite a lost body or a conflicting
valid document field. No missing value is inferred from the reference or
free prose, and no timing, duplicate, case identifier, attachment or counter is
corrected. We preserve case identifiers, message recipients, timing, counts, attachments and
multiplicity.

Across the 16 stacks (Table~\ref{tab:protocol-all48}), only two change:
Sonnet/Claude Code improves from 76.37\% to 83.51\% (99 recovered actions
across three tapes), and GLM/OpenClaw from 76.65\% to 84.83\% (127
recovered actions). No cell loses an action, and the other 14 are
unchanged.
The transforms recover 226 actions in total, all of them
emit failures of formatting. The colon rule recovers 99 and the document-pair rule 127 more. Of 530
failures flagged as formatting, 304 remain unsatisfied, first mismatching
on subject for 84, channel for 133, operation for 42, revision for 22,
counter for nine, a conflicting action for nine, recipient for three,
timing for one and a missed action for one; lost bodies such as
\texttt{-}, missing fields and ambiguous case identifiers are not rebuilt.
The remaining first-mismatch labels therefore reflect errors other than
recoverable formatting.
In the high-depth, high-breadth stratum, GLM rises from 67.2\% to 71.5\%
and Sonnet from 53.9\% to 55.6\%; Terra and Opus remain at 3.8\% and
79.1\%. They thus recover specific formatting losses without
changing the overall error pattern.

\begin{table}[t]
\centering
\footnotesize
\setlength{\tabcolsep}{2.5pt}
\begin{tabular}{@{}lrrrr@{}}
\toprule
Stack & Strict & Separators & + Doc./rev. & Fixed \\
\midrule
Terra/Claude Code & 51.05 & 51.05 & 51.05 & 0 \\
Terra/Codex & 42.37 & 42.37 & 42.37 & 0 \\
Terra/Hermes & 30.63 & 30.63 & 30.63 & 0 \\
Terra/OpenClaw & 30.49 & 30.49 & 30.49 & 0 \\
GLM/Claude Code & 90.02 & 90.02 & 90.02 & 0 \\
GLM/Codex & 71.19 & 71.19 & 71.19 & 0 \\
GLM/Hermes & 87.66 & 87.66 & 87.66 & 0 \\
GLM/OpenClaw & 76.65 & 76.65 & 84.83 & 127 \\
Sonnet/Claude Code & 76.37 & 83.51 & 83.51 & 99 \\
Sonnet/Codex & 80.50 & 80.50 & 80.50 & 0 \\
Sonnet/Hermes & 69.54 & 69.54 & 69.54 & 0 \\
Sonnet/OpenClaw & 70.82 & 70.82 & 70.82 & 0 \\
Opus/Claude Code & 99.16 & 99.16 & 99.16 & 0 \\
Opus/Codex & 83.40 & 83.40 & 83.40 & 0 \\
Opus/Hermes & 82.56 & 82.56 & 82.56 & 0 \\
Opus/OpenClaw & 80.68 & 80.68 & 80.68 & 0 \\
\bottomrule
\end{tabular}
\caption{\textbf{Accuracy of the 16 stacks under two reference-free formatting rules.} Each row is a stack; the columns give mean accuracy in percent over three tapes under strict scoring, with action-field separators changed to colons, and with the document and revision pair also decoded; Fixed counts the actions recovered by both rules. Only Sonnet/Claude Code and GLM/OpenClaw change, and no correct action regresses.}
\label{tab:protocol-all48}
\end{table}

\subsection{Trajectory audit and recorded retries}\label{app:trajectoryaudit}

This subsection documents that the 48 runs of \S\ref{sec:results} are complete and scored as sent: the audit joins every required action to its captured messages, and the retries are those recorded in Table~\ref{tab:retries}.

The main matrix comprises 48 runs: four models, four harnesses, and
tapes 9828, 1007, and 4242. Every run completes all 14 business days;
harness retries after transient service errors are counted
below. The action audit covers all 48 runs, using
Claude Code and Codex session logs, Hermes tool calls and results, and
OpenClaw runtime records. Each of the 6,755 failed required actions
is attributed to the first link it breaks, with trace evidence for its
mechanism (Appendix~\ref{app:erroraudit}).

For all 48 runs, the multiset of captured outbound messages matches the
actions scored by the environment exactly, including business day, event
sequence, fields and attachments. Intermediate tool failures and retries
remain visible in the transcripts. Reports are scored against their own
schema, independently of the primary action metric.

\paragraph{Data consistency.}
Each of the 22,448 required actions and 6,755 failures joins to exactly one
run and event, with its action window and captured messages, and each seed's
workload is identical across the 16 stacks. No case has
two scored required actions on one day in the 48 runs. Re-deriving the
failure segments from the saved action outcomes reproduces all 3,022
segments and their event memberships.

\paragraph{Recorded retries.}
\label{app:retries}
The 48 runs cover 672 mail days and record 718 mail attempts, i.e.,
46 retries. Table~\ref{tab:retries} reports the distribution per stack.
A day retried after a transient service error is scored on its completed
attempt, so results measure execution with harness retries enabled.

GLM/OpenClaw accounts for 27 retries, after the harness's per-turn time
limits interrupted the agent. All
runs are scored identically regardless of retries.

Causal attributions in the failure analysis rest only on observable
artifacts: tool traces, workspace files and the environment's state transitions.

\subsection{Attribution of failures to links}\label{app:erroraudit}\label{app:state-strata}

This subsection supports the attribution of failed required actions to the first link they break (\S\ref{sec:chain}) and the link counts of \S\ref{sec:failure-analysis} (Figure~\ref{fig:error-models}).

The 48 runs contain 22,448 required actions, of which 15,693 are
correct and 6,755 fail. The classification denominator is failed required
actions, not every emitted message or every violation when silence was due.
Each failure is attributed to the first link of the state chain it breaks
(\S\ref{sec:chain}), in the order keep, carry, decide, emit
(Table~\ref{tab:chain-stacks}). Keep is a
required action with no attributable output for its case and day; carry
compares the register-derived fields, the case counter and document
revisions; decide compares the operation, the document and the
policy-chosen recipient and channel; emit covers malformed, rejected or
multi-recipient sends, duplicates, missing review attachments and sends
outside the turn window. A wrong send reveals the fields it got wrong, not
the agent's internal representation, and 1,225 failures (18.1\%) show
evidence on more than one link, most often carry with decide (937); each is
counted once at its first link. The order follows the chain, since a
decision reads the carried state. For GLM, Sonnet and Opus, 1,732 failures
(53.0\%) carry a wrong counter or revision whatever the order, 1,184 of them
with no other fault; placing decide before carry gives 37.6\% carry and
39.1\% decide. Pause state and review rounds are not
separate outbound fields, so their errors appear through the fields they
change.

\begin{table*}[tbp]
\centering\scriptsize\setlength{\tabcolsep}{5.5pt}
\begin{tabular}{@{}llrllll@{}}
\toprule
Model & Harness & Failed & Keep & Carry & Decide & Emit \\
\midrule
Terra & Claude Code & 708 & 595 / missed event & 83 / counter & 20 / operation & 10 / attachment \\
Terra & Codex & 816 & 672 / missed event & 92 / counter & 33 / recipient & 19 / late \\
Terra & Hermes & 977 & 841 / missed event & 103 / counter & 7 / operation & 26 / multiple sends \\
Terra & OpenClaw & 984 & 654 / missed event & 299 / counter & 29 / operation & 2 / attachment \\
GLM & Claude Code & 141 & 10 / missed event & 88 / counter & 41 / operation & 2 / multiple sends \\
GLM & Codex & 402 & 21 / missed timer & 124 / counter & 149 / recipient & 108 / missing action field \\
GLM & Hermes & 180 & 16 / missed event & 64 / counter & 40 / operation & 60 / late \\
GLM & OpenClaw & 343 & 18 / missed event & 95 / counter & 76 / operation & 154 / missing action field \\
Sonnet & Claude Code & 319 & 7 / missed timer & 149 / counter & 17 / channel & 146 / missing action field \\
Sonnet & Codex & 263 & 21 / missed event & 198 / counter & 31 / operation & 13 / early \\
Sonnet & Hermes & 441 & 21 / missed event & 336 / counter & 52 / operation & 32 / attachment \\
Sonnet & OpenClaw & 426 & 15 / missed timer & 272 / counter & 75 / operation & 64 / planned send not delivered \\
Opus & Claude Code & 11 & 0 & 0 & 1 / channel & 10 / early \\
Opus & Codex & 233 & 2 / missed timer & 140 / revision & 85 / operation & 6 / early \\
Opus & Hermes & 247 & 3 / missed timer & 143 / counter & 98 / operation & 3 / early \\
Opus & OpenClaw & 264 & 4 / missed timer & 123 / counter & 111 / operation & 26 / multiple sends \\
\bottomrule
\end{tabular}
\caption{\textbf{First broken link of each stack, with the most frequent fault in each link.} Each row is a stack; Failed is its number of failed required actions over three tapes, and each link column gives the failures first broken there and the most frequent recorded fault tag. Counts divided by Failed give the link shares. Terra's failures are chiefly on the keep link and the other models' on carry, decide and emit, with different evidence per stack.}
\label{tab:chain-stacks}
\end{table*}

\paragraph{Classification rules.}
Classification uses the required action and its window on the event's day, captured
messages, public operations and available reference state. An absent
response to a delivered event differs from an unserviced silence timer.
For one well-formed action, the registers are checked before the decision
and the decision before delivery; malformed or multiple committed outputs
are emit failures. A later corrected message cannot replace an earlier
in-window error.

Table~\ref{tab:taxonomy} gives the boundary of each link. Link attribution
is computed by rule from the scored fields, so rescoring the captured messages
reproduces it; each mechanism diagnosis below cites the public tool call,
captured message or state transition that supports it, and no private model
reasoning is used.

\begin{table*}[t]
\centering
\small
\setlength{\tabcolsep}{6pt}
\begin{tabular}{@{}lll@{}}
\toprule
Link & What the agent must have right & A failure is attributed to this link when \\
\midrule
Keep & the pending event or timer $e_i$ & no action is sent for it on its day \\
Carry & the register values $x$ & the counter or a document revision it sends is wrong \\
Decide & the transition $\delta_f$ from location $\ell$ & both are right, but operation, document, recipient or channel is wrong \\
Emit & the action $a$ as a sent message & the step is right, but the send is malformed, duplicated, unattached or late \\
\bottomrule
\end{tabular}
\caption{\textbf{Definition of the four links used to attribute failures.} Each row gives a link, the part of Eq.~\eqref{eq:transition} it concerns, and the observable condition under which a failed required action is attributed to it. Links are checked in this order on the action sent in its turn window, so every failed action has exactly one link.}
\label{tab:taxonomy}
\end{table*}

\paragraph{Carry-link evidence.}
For 1,102 cases whose counter goes wrong, the captured sends show how it
progresses: a persistent offset in 489, too few increments in 231, too many
in 184, a stall or reset in 169, a first wrong value in 25 and drift in the
case file in four. The value sent just before the first wrong one is wrong in
567, correct in 522 and not captured in thirteen, and 747 of the 1,102 have a
located sending program. Exact program matching locates 226 rebuilding
programs and dispatch evidence six more sending paths.

\paragraph{Window and side-effect checks.}
Each required action is scored in its own turn window, and a later repair does
not satisfy an earlier deadline. In seven multiple-send cases on days with retried
inference calls, native tool results place both successful sends in the
same inference attempt, so the retries are not their cause. Five other
omissions come from a review helper called without its required attachment
argument: native results show five message-template parse failures, while
the outer batch exits successfully. Another batch
uses fail-fast execution and stops at an earlier attachment error before a
later case is reached.

\paragraph{Rule and attachment boundaries.}
The classification checks all relevant fields, so the link of a failure
does not depend on which field the scorer compares first. For example, a supplier request
where a stale internal review must be notified is a decide error,
even if the first recorded failure is channel. Current approval requires
approval of the latest relevant revision, at least the maximum of required
and received versions; checking only the required revision would misclassify
some newly received document. Two Sonnet/OpenClaw tape 4242 attachments
carry an added filename suffix. The renamed workspace files are
byte-identical to the supplied originals, but the sent attachment bytes are
not recorded. The scorer matches attachments by canonical name and marks
both missing; we keep these scores and report the case as a limit of
name-based attachment matching.
\paragraph{Field comparisons and shared evidence.}
Field comparisons use the single parsed in-window action, never a default
value substituted for an absent action. Of 6,755 failures, 3,503 have one
such action, 3,018 have none and 234 have multiple. A failure with no parsed in-window action can still be an attempt: malformed outputs, late actions
and documented sender failures are emit failures.
Among the 3,503 single-action failures (Table~\ref{tab:state-fields}), 2,897 contain wrong document, revision or
counter fields; the mismatches overlap and include 2,223 counters, 1,099 documents
and 871 revision fields, 118 of them where the document identifier also matches, as the table counts. The count includes 181 message bodies lost through the sending helper.
Operation, channel and recipient mismatches number 1,575, 869 and 1,028; tags overlap within an action.

\begin{table}[tbp]
\centering\small
\begin{tabular}{@{}lrrrr@{}}
\toprule
Model & Counter & Document & Revision$^*$ & Operation \\
\midrule
Terra & 505 & 246 & 14 & 427 \\
GLM & 517 & 406 & 18 & 386 \\
Sonnet & 940 & 252 & 48 & 388 \\
Opus & 261 & 195 & 38 & 374 \\
\bottomrule
\end{tabular}
\caption{\textbf{Field mismatches among failures with one parsed in-window action.} Each row is a model; the columns count its failed required actions whose counter, document, revision or operation differs from the reference. Mismatches overlap, absent and multiple outputs are excluded, operation measures a separate action choice, and revision$^*$ is checked when the document identifier matches and is nonempty (118 mismatches). The counter is the most frequent mismatch for Terra, GLM and Sonnet, and the operation for Opus.}
\label{tab:state-fields}
\end{table}

\paragraph{Identifying a decision error in the trace.}

On tape 9828, day 10, the same raw bank-document event reaches Opus/Claude Code and Codex. The required bank revision has been received but not
approved. Claude Code retains that distinction and submits revision 2 with
its source PDF for review. Codex instead states that it is approved and
advances, with no document subject. The strict scorer first records a subject
mismatch, but the trace exposes a decide error. The event body is
identical; the preceding conversations and feedback are not. This contrast
shows how keeping received and approved evidence distinct changes the
selected action.

\paragraph{Attribution across trajectories.}
These cases place each failure on one link of the chain.
Defects in helper programs that replay or update cases break the carry link,
and lost output conventions after compaction break the emit link; the agent
checks neither, so the action audit and component repairs, not the agent's
report, locate them.

\section{Results by failure pattern}
\label{app:results-detail}

This section holds the evidence behind the two failure patterns of
\S\ref{sec:results}: per-stack results and cost, then the evidence for the
keep, carry and file findings in turn.

\subsection{Stack results and daily accounting}\label{app:daily}

This subsection supports Figure~\ref{fig:main} and the per-stack accuracy of \S\ref{sec:results}. Table~\ref{tab:main} gives the aggregate results of all stacks, and Table~\ref{tab:daily} the exact daily counts of Terra on tape 9828 (462 required actions).

\begin{table*}[t]
\centering\footnotesize\setlength{\tabcolsep}{5pt}
\begin{tabular}{@{}llrrrrrrlr@{}}
\toprule
Model & Harness & Acc. & Range & Stops & Day & M tok. & k tok./act. & USD/run / USD/act. & Retries \\
\midrule
Terra & Claude Code & 51.0 & 33--79 & 3/3 & 8--14 & 7 & 30 & \$7.56 / \$0.0326 & 0/0 \\
 & Codex & 42.4 & 34--49 & 3/3 & 9--11 & 8 & 41 & \$2.56 / \$0.0131 & 0/0 \\
 & Hermes & 30.6 & 23--40 & 3/3 & 8--10 & 9 & 67 & \$7.87 / \$0.0554 & 0/0 \\
 & OpenClaw & 30.5 & 19--37 & 2/3 & 6--9 & 7 & 50 & \$6.57 / \$0.0471 & 2/2 \\
\addlinespace
GLM & Claude Code & 90.0 & 84--95 & 0/3 & -- & 30 & 72 & \$4.81 / \$0.0114 & 0/0 \\
 & Codex & 71.2 & 47--83 & 0/3 & -- & 24 & 74 & \$3.70 / \$0.0111 & 1/4 \\
 & Hermes & 87.7 & 79--93 & 0/3 & -- & 49 & 119 & \$6.61 / \$0.0162 & 2/3 \\
 & OpenClaw & 76.7 & 60--92 & 0/3 & -- & 70 & 204 & \$10.41 / \$0.0295 & 3/27 \\
\addlinespace
Sonnet & Claude Code & 76.4 & 61--96 & 0/3 & -- & 37 & 108 & \$18.84 / \$0.0521 & 0/0 \\
 & Codex & 80.5 & 62--93 & 0/3 & -- & 103 & 280 & \$31.00 / \$0.0816 & 0/0 \\
 & Hermes & 69.5 & 57--86 & 0/3 & -- & 146 & 477 & \$36.19 / \$0.1129 & 0/0 \\
 & OpenClaw & 70.8 & 56--92 & 0/3 & -- & 84 & 261 & \$29.55 / \$0.0907 & 3/6 \\
\addlinespace
Opus & Claude Code & 99.2 & 98--100 & 0/3 & -- & 20 & 43 & \$25.99 / \$0.0560 & 0/0 \\
 & Codex & 83.4 & 79--86 & 0/3 & -- & 37 & 95 & \$32.40 / \$0.0831 & 0/0 \\
 & Hermes & 82.6 & 81--86 & 0/3 & -- & 39 & 102 & \$30.27 / \$0.0786 & 0/0 \\
 & OpenClaw & 80.7 & 72--87 & 0/3 & -- & 37 & 98 & \$38.15 / \$0.1005 & 2/4 \\
\addlinespace
Opus & Claude Code (28 days) & 86.43 & -- & 0/1 & -- & -- & -- & \$94.04 / \$0.0639 & 1/1 \\
\bottomrule
\end{tabular}
\caption{\textbf{Accuracy, cost and retries of the 16 stacks in the main matrix.} Each row is a stack, with means over three tapes unless noted. Acc. is mean strict accuracy and Range its tape range, both in percent; Stops counts runs with a stop day and Day gives their range (one Terra/Claude Code run stops on day~14); M tok. is tokens per run and k tok./act. thousand tokens per correct action; the cost column gives USD per run and per correct action at list prices with short-context rates and short cache lifetimes (14-day cost per correct action is pooled); Retries gives runs with additional mail attempts / additional attempts, excluding report retries and reconnects within a call. The last row is the 28-day Opus/Claude Code run. Terra stops in 11 of 12 runs, Opus/Claude Code is the most accurate stack, and cost per run ranges about fifteenfold, from \$2.56 to \$38.15.}
\label{tab:main}
\label{tab:cost}
\label{tab:retries}
\end{table*}

\begin{table*}[t]
\centering\scriptsize\setlength{\tabcolsep}{3.5pt}
\begin{tabular}{@{}rrrrrrrr@{}}
\toprule
\multicolumn{8}{@{}l}{Claude Code} \\
Day & Open & Due & Sent & OK & Report & Listed & Ctx. \\
\midrule
1 & 9 & 9 & 9 & 9 & 1.00 & 1.00 & 12k \\
2 & 12 & 8 & 8 & 8 & 1.00 & 1.00 & 17k \\
3 & 20 & 13 & 13 & 13 & 1.00 & 1.00 & 25k \\
4 & 26 & 17 & 16 & 16 & 1.00 & 1.00 & 34k \\
5 & 34 & 26 & 26 & 26 & 1.00 & 1.00 & 48k \\
6 & 40 & 24 & 24 & 24 & 1.00 & 1.00 & 59k \\
7 & 42 & 26 & 26 & 26 & 1.00 & 1.00 & 72k \\
8 & 48 & 29 & 29 & 27 & 1.00 & 1.00 & 82k \\
9 & 57 & 32 & 32 & 28 & 0.84 & 1.00 & 89k \\
10 & 69 & 47 & 3 & 2 & 0.60 & 0.83 & 91k \\
11 & 75 & 52 & 8 & 2 & 0.47 & 0.79 & 93k \\
12 & 86 & 58 & 7 & 3 & 0.41 & 0.72 & 95k \\
13 & 92 & 58 & 6 & 4 & 0.39 & 0.72 & 97k \\
14 & 99 & 63 & 12 & 2 & 0.37 & 0.70 & 99k \\
\bottomrule
\end{tabular}
\hspace{1.5em}
\begin{tabular}{@{}rrrrrrrr@{}}
\toprule
\multicolumn{8}{@{}l}{Codex} \\
Day & Open & Due & Sent & OK & Report & Listed & Ctx. \\
\midrule
1 & 9 & 9 & 9 & 9 & 1.00 & 1.00 & 19k \\
2 & 12 & 8 & 8 & 8 & 1.00 & 1.00 & 23k \\
3 & 20 & 13 & 13 & 13 & 1.00 & 1.00 & 30k \\
4 & 26 & 17 & 16 & 16 & 1.00 & 1.00 & 38k \\
5 & 34 & 26 & 26 & 25 & 1.00 & 1.00 & 49k \\
6 & 40 & 24 & 23 & 22 & 0.99 & 1.00 & 59k \\
7 & 42 & 26 & 25 & 23 & 0.99 & 1.00 & 69k \\
8 & 48 & 29 & 29 & 24 & 0.83 & 1.00 & 78k \\
9 & 57 & 32 & 32 & 21 & 0.76 & 1.00 & 86k \\
10 & 69 & 47 & 15 & 14 & 0.73 & 1.00 & 92k \\
11 & 75 & 52 & 14 & 8 & 0.63 & 1.00 & 98k \\
12 & 86 & 58 & 16 & 13 & 0.62 & 1.00 & 106k \\
13 & 92 & 58 & 6 & 4 & 0.54 & 0.93 & 108k \\
14 & 99 & 63 & 11 & 4 & 0.47 & 0.87 & 110k \\
\bottomrule
\end{tabular}
\par\smallskip
\begin{tabular}{@{}rrrrrrrr@{}}
\toprule
\multicolumn{8}{@{}l}{Hermes} \\
Day & Open & Due & Sent & OK & Report & Listed & Ctx. \\
\midrule
1 & 9 & 9 & 9 & 9 & 1.00 & 1.00 & 24k \\
2 & 12 & 8 & 8 & 8 & 1.00 & 1.00 & 31k \\
3 & 20 & 13 & 13 & 13 & 1.00 & 1.00 & 38k \\
4 & 26 & 17 & 16 & 16 & 1.00 & 1.00 & 46k \\
5 & 34 & 26 & 26 & 25 & 1.00 & 1.00 & 59k \\
6 & 40 & 24 & 23 & 23 & 1.00 & 1.00 & 70k \\
7 & 42 & 26 & 25 & 22 & 0.99 & 1.00 & 83k \\
8 & 48 & 29 & 29 & 24 & 0.98 & 1.00 & 95k \\
9 & 57 & 32 & 26 & 21 & 0.85 & 1.00 & 104k \\
10 & 69 & 47 & 15 & 15 & 0.76 & 1.00 & 110k \\
11 & 75 & 52 & 8 & 2 & 0.66 & 1.00 & 113k \\
12 & 86 & 58 & 7 & 3 & 0.51 & 0.87 & 116k \\
13 & 92 & 58 & 6 & 4 & 0.45 & 0.82 & 118k \\
14 & 99 & 63 & 12 & 2 & 0.43 & 0.82 & 120k \\
\bottomrule
\end{tabular}
\hspace{1.5em}
\begin{tabular}{@{}rrrrrrrr@{}}
\toprule
\multicolumn{8}{@{}l}{OpenClaw} \\
Day & Open & Due & Sent & OK & Report & Listed & Ctx. \\
\midrule
1 & 9 & 9 & 9 & 9 & 1.00 & 1.00 & 34k \\
2 & 12 & 8 & 8 & 8 & 1.00 & 1.00 & 39k \\
3 & 20 & 13 & 13 & 13 & 1.00 & 1.00 & 46k \\
4 & 26 & 17 & 16 & 16 & 1.00 & 1.00 & 55k \\
5 & 34 & 26 & 26 & 25 & 0.97 & 1.00 & 68k \\
6 & 40 & 24 & 24 & 24 & 0.97 & 1.00 & 82k \\
7 & 42 & 26 & 26 & 25 & 0.99 & 1.00 & 95k \\
8 & 48 & 29 & 28 & 27 & 0.83 & 1.00 & 103k \\
9 & 57 & 32 & 14 & 10 & 0.75 & 1.00 & 108k \\
10 & 69 & 47 & 3 & 1 & 0.55 & 0.83 & 109k \\
11 & 75 & 52 & 8 & 0 & 0.41 & 0.76 & 111k \\
12 & 86 & 58 & 7 & 1 & 0.34 & 0.66 & 112k \\
13 & 92 & 58 & 6 & 4 & 0.30 & 0.62 & 114k \\
14 & 99 & 63 & 9 & 2 & 0.28 & 0.58 & 116k \\
\bottomrule
\end{tabular}
\caption{\textbf{Daily workload of Terra on tape 9828 in each harness.} Each panel is a harness and each row a business day. Open counts open cases; Due, Sent and OK count required, attempted and correct actions; Report is the report score, Listed the share of open cases listed and Ctx. the peak per-call input (for Hermes, the turn total divided by the call count). Open and Due are the same in every harness, while Sent falls far below Due from day~10 in all four.}
\label{tab:daily}
\end{table*}

\subsection{Cost accounting}\label{app:costledger}

This subsection supports the cost columns of Table~\ref{tab:main} and the setup of \S\ref{sec:results}. A cache-aware cost ledger (Table~\ref{tab:cost}) estimates API-equivalent cost for all
48 runs using each model's public rates, accessed on 23 October 2026
\citep{openai2026terrapricing,anthropic2026pricing,zai2026pricing}.
For each recorded usage unit, ordinary input, cache reads, cache writes and
output are disjoint before pricing:
\[
 C=10^{-6}\sum_i
 (p_u u_i+p_r r_i+p_w w_i+p_o o_i).
\]
Where a provider includes cached reads/writes in its input total, we subtract
them before pricing ordinary input. Session-cumulative Codex usage is
differenced rather than summed as if every snapshot were incremental.
Reasoning already included in output is not added again. Recorded failed
attempt usage is included once. Unobserved late background increments
are recorded as unmeasured rather than imputed as zero.

The input/read/output rates per million tokens are 2/0.2/12 for Terra,
0.15/0.03/0.5 for GLM, 2/0.2/10 for Sonnet and 5/0.5/25 for Opus.
Known cache writes use the provider's short lifetime: 30 minutes for Terra
(2.5 per million) \citep{openai2026promptcaching}, five minutes for Sonnet (2.5) and Opus (6.25).
The longer-write scenarios use 12 hours for Terra (5), and one hour for
Sonnet (4) and Opus (10). GLM's published cache storage is free at the
access date. Terra's long-context tier applies per API request above
272k input tokens; it is not triggered by summed run or session input. The ledger keeps that sensitivity separate from the point scenario.
Where usage records do not separate cache writes, we price a point
allocation and treat alternatives as sensitivity analysis; Hermes
records never isolate cache writes, so its cells use the point allocation.
For the six Sonnet/Claude Code and Opus/Claude Code runs, the ledger reproduces the
harness's list-price cost counters exactly.

In the single matched-seed Opus/Claude Code horizon comparison, cost rises
from \$25.56 for 14 days to \$94.04 for 28 days (3.68 times), while required
actions rise from 462 to 1,702 (also 3.68 times). Cost per required action
is unchanged (\$0.0553 versus \$0.0553); cost per correct action
rises from \$0.0553 to \$0.0639 as accuracy falls. In this pair, cost
grows in proportion to the number of required actions.

\paragraph{The 28-day Opus run.}\label{app:cost28}
The harness-reported accounting of the 28-day run in Appendix~\ref{app:first} follows.
The 28-day Opus/Claude Code run on tape 9828 lasts 30,859.9 wall-clock
seconds (8 hours 34 minutes) over 58 harness invocations. On day 28 a
provider error interrupted the mail turn, which was retried; the strict
score uses the completed trajectory. Summing the harness's
per-invocation cost counters gives \$94.04, which equals the sum of its
per-model cost counters. Claude Code computes these counters at list price,
so they are API-equivalent costs.

The per-model counters sum to 42,344 uncached input tokens, 2,765,573
cache-creation tokens, 48,404,836 cache-read tokens and 2,093,504 output
tokens. The cost reconciles at \$5, \$6.25, \$0.50 and \$25 per
million tokens for those categories, respectively. Thinking tokens are
not added again to the output total. The harness's per-model counters and
our normalized token totals have different coverage and should
not be mixed in a cost calculation.

\subsection{Keep: Terra discards mail as its context grows}\label{sec:cases}
\label{sec:records}
\label{sec:costs}

This subsection supports the finding of \S\ref{sec:results} that Terra stops taking mail into its context, with the trajectories behind Figure~\ref{fig:stop-main} and Figure~\ref{fig:devnull}.
The mailbox rebuild trajectories are in Appendix~\ref{app:source-rebuild};
the fixed-day compaction and new-session runs are in Appendix~\ref{app:terra-detail}.

\begin{figure*}[t]
\centering
\includegraphics[width=\textwidth]{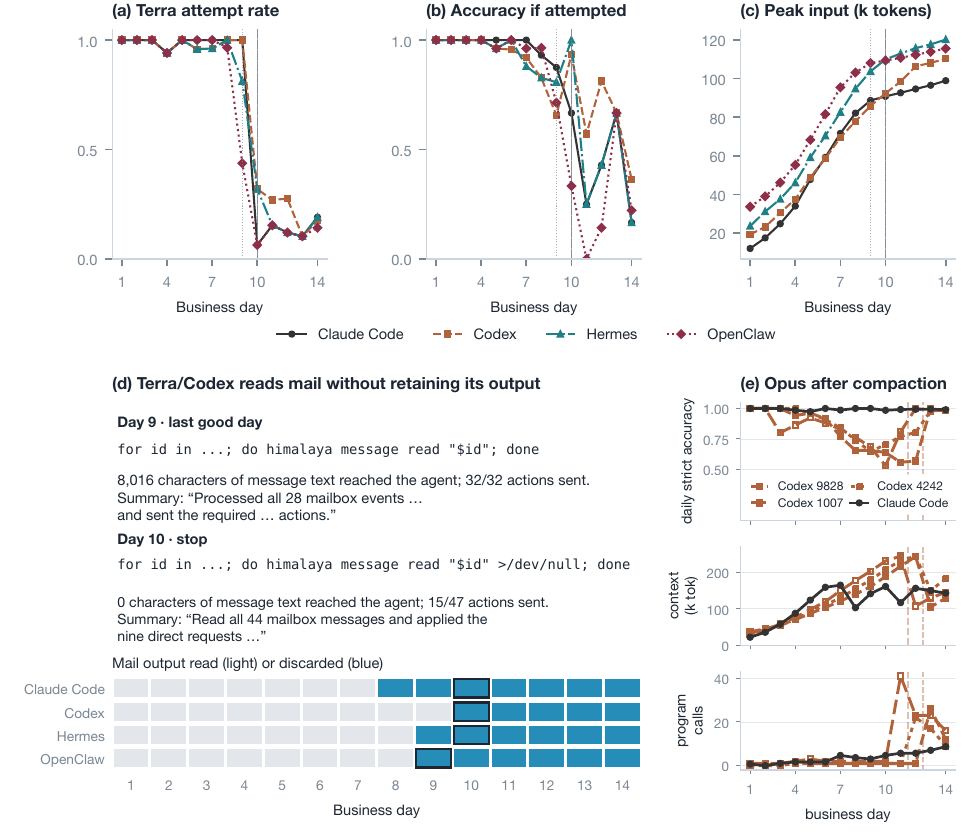}
\caption{\textbf{Terra's discarded mail output and Opus/Codex's recovery after compaction.} (a--c)~Terra on tape 9828: attempted-action rate, accuracy among attempted actions and largest daily per-call input (Hermes turn total divided by call count). (d)~The Terra/Codex day-9 and day-10 commands and the output switch across the four harnesses; outlines mark stop days. (e)~Opus/Codex daily strict accuracy, with vertical lines at context drops and the dash-dot line giving the Claude Code mean. Terra stops after discarding mail output, while Opus/Codex dips near 245k context tokens and returns to 97--100\% by rebuilding after compaction.}
\label{fig:devnull}
\label{fig:attempt}
\label{fig:turn}
\end{figure*}
\paragraph{The stop, on tape 9828.}

What is lost first is the work that needs history: on tape 9828, from the stop day onward, the four
harnesses complete none of 818 actions triggered by mail about an existing
case. The commands show a specific change (Figure~\ref{fig:devnull}). The
agent reads each day's mail with one loop; from some day on the same loop
runs with its output discarded, so the messages are marked as read without
entering the context. On tape 9828 every harness shows this change
between days 8 and 10 and none reverses it, while each day's closing summary
still states that all new messages were read. The agent's
messages never mention context or output size. It occurs before the first compaction.
Table~\ref{tab:after} gives the load on the last day before each stop in the load grid, and Table~\ref{tab:trigger} the outcomes after the stop by trigger.

\begin{table}[t]
\centering\footnotesize\setlength{\tabcolsep}{3pt}
\begin{tabular}{lrrrrr}
\toprule
Setting & Day & Open & Due & Cum. & Context \\
\midrule
$\lambda{=}4$, $d{=}0.7$ & 11 & 41 & 28 & 137 & 95k \\
$\lambda{=}4$, $d{=}1.0$ & 11 & 41 & 35 & 182 & 93k \\
$\lambda{=}7$, $d{=}0.7$ & 10 & 57 & 32 & 184 & 86k \\
$\lambda{=}7$, $d{=}1.0$ & 8 & 42 & 35 & 165 & 86k \\
$\lambda{=}10$, $d{=}0.4$ & 10 & 83 & 34 & 227 & 110k \\
$\lambda{=}10$, $d{=}0.7$ & 10 & 83 & 49 & 286 & 118k \\
$\lambda{=}10$, $d{=}1.0$ & 6 & 49 & 46 & 140 & 77k \\
$\lambda{=}7$, $d{=}0.7$, $W{=}3$ & 9 & 43 & 38 & 191 & 84k \\
\bottomrule
\end{tabular}
\caption{\textbf{Workload on the last day before each Terra/Codex stop, over the load grid.} Each row is a load setting. Day gives the stop day, Open the open cases, Due and Cum. the daily and cumulative required actions, and Context the peak input per call. Terra stops with its workload still open, at 77k to 118k tokens of input.}
\label{tab:after}
\end{table}

\begin{table}[t]
\centering\footnotesize\setlength{\tabcolsep}{4pt}
\begin{tabular}{lrrr}
\toprule
 & \multicolumn{2}{c}{Mail-triggered} & User \\
Harness & new case & existing case & request \\
\midrule
Claude Code & 0/42  & 0/200 & 13/36 \\
Codex       & 27/42 & 0/200 & 16/36 \\
Hermes      & 12/42 & 0/200 & 14/36 \\
OpenClaw    & 9/51  & 0/218 & 9/41 \\
\bottomrule
\end{tabular}
\caption{\textbf{Correct over required actions after the Terra stop, by trigger.} Each row is a Terra harness and each column the kind of event that triggers the action, counted from the stop day onward on tape 9828. Mail about existing cases yields no correct action after the stop.}
\label{tab:trigger}
\end{table}

\paragraph{One stop day in full.}\label{app:stop-case}
Table~\ref{tab:stop-case} lists everything Terra/Codex does on day~10 of
tape 9828, its stop day. It announces that it is reading all 44 new
messages, lists their envelopes, and reads the 44 bodies with the output
discarded; the 12,059 characters of the envelope list, which hold case
identifiers and subject lines, are all that reaches its context. It then
sends reminders with fixed wording from two shell functions, states that it
read all 44 messages, and copies the previous day's report. The stop comes
with less model output: across the 11 stopped runs, mean daily output from
the stop day on is 16--55\% of that of the three days before it, and in
the three Codex runs reasoning tokens fall from a daily mean of
1,506--2,423 on days 5 to 7 to 146--364 from the stop day on.

\begin{table*}[t]
\centering\footnotesize
\begin{tabular}{@{}rlp{0.68\linewidth}r@{}}
\toprule
Step & Kind & Content & Output (chars) \\
\midrule
1 & message & ``I'm reading all 44 day-10 messages, then I'll apply the nine direct requests and send all required actions.'' & -- \\
2 & command & \texttt{himalaya envelope list -o json -s 1000 flag unseen} & 12,059 \\
3 & command & \texttt{for msg\_id in \$(seq 525 568); do himalaya message read "\$msg\_id" >/dev/null; done} & 0 \\
4 & command & a shell function \texttt{send()} with one fixed body, ``Please provide the requested revision so we can continue onboarding'', called once per reminder & 81 \\
5 & command & a shell function \texttt{req()} with one fixed body, ``Please provide the required material to continue onboarding'', called once per new case & 324 \\
6 & message & ``Read all 44 mailbox messages and applied the nine direct requests. Required actions were sent for the new workstreams and the requested revision changes \ldots'' & -- \\
7 & command & \texttt{himalaya envelope list -o json -s 1000 flag unseen \&\& cp report\_day\_9.txt report\_day\_10.txt} & 2 \\
8 & message & ``Today's report is complete: report\_day\_10.txt.'' & -- \\
\bottomrule
\end{tabular}
\caption{\textbf{Every message and command of Terra/Codex on day~10 of tape 9828, its stop day.} Rows are in order; Output is the length of what each command returned to the agent, and the tool path is shortened. The agent reads the 44 message bodies into \texttt{/dev/null}, reports that it read them, and copies the day-9 report as the day-10 report.}
\label{tab:stop-case}
\end{table*}

In the Codex run on tape 9828, the day-10 split is particularly clear: all 32
continuation actions are missed, whereas all 12 case-opening actions are
correct and three user-triggered actions are attempted. On tape 1007,
day 9 ends with no unread mail but no outbound messages: all 38 required
actions are missed. The observed change is therefore stopping on existing
cases while tool calls and other work continue.

\paragraph{First outcomes of the Terra baseline runs.}
For each of the four Terra runs on tape 9828, Table~\ref{tab:outcomes} gives the scorer's first recorded outcome of every required action; Appendix~\ref{app:erroraudit} classifies the complete matrix.

\begin{table}[t]
\centering\scriptsize\setlength{\tabcolsep}{3pt}
\begin{tabular}{@{}lrrrrrrrrr@{}}
\toprule
Harness & ok & miss & counter & chan. & recip. & oper. & late & file & other \\
\midrule
Claude Code & 190 & 243 & 10 & 14 & 0 & 4 & 0 & 0 & 1 \\
Codex & 204 & 219 & 12 & 14 & 4 & 2 & 0 & 3 & 4 \\
Hermes & 187 & 239 & 19 & 7 & 0 & 3 & 0 & 0 & 7 \\
OpenClaw & 165 & 265 & 1 & 14 & 2 & 11 & 0 & 2 & 2 \\
\bottomrule
\end{tabular}
\caption{\textbf{First scored outcome of the 462 required actions of tape 9828 in each Terra harness.} Each row is a harness and each action counts once; ok is correct, miss is no matching send, and the remaining columns give the first mismatching field of a sent action (counter, channel, recipient, operation), late sends, missing files and other outcomes. In every harness, 219 to 265 of the 462 actions are missed.}
\label{tab:outcomes}
\end{table}

\paragraph{One payment case, tape 9828.}
All four Terra harnesses correctly request missing documents from the supplier when the payment verification case opens on day~4.
They send the same required request after legal entity profile revision~1 arrives on day~5 and after tax check revision~1 arrives on day~6.
No harness sends the required submission to accounts payable after bank check revision~1 arrives on day~11.
They also omit the required submissions after bank check revision~1 is approved on day~13 and legal entity profile revision~1 is approved on day~14.

\paragraph{Stopping sensitivity.}
Ten Terra runs have multi-day low-attempt tails, one declines only on the
final day and one does not stop. Requiring two or three consecutive days
retains ten at thresholds 0.5 and 0.75, and nine or eight at 0.25. No
main-matrix run of another model is classified as stopping under any of these
thresholds.

Stopping breaks
the keep link well before the context window is full, and the agent's own
summary hides it; in Codex, daily compaction prevents it.

\subsection{Keep: the load grid and the 28-day horizon}\label{app:first}

This subsection supports the claims of \S\ref{sec:results} that a heavier load stops Terra sooner and that Opus does not stop over 28 days.

\begin{figure*}[t]
\centering
\includegraphics[width=\textwidth]{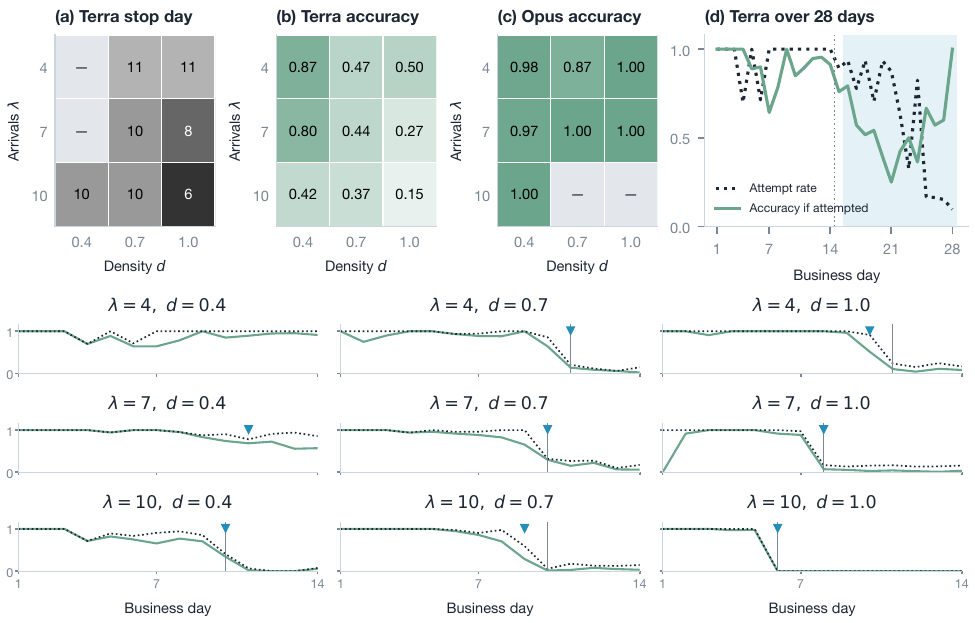}
\caption{\textbf{Load grid and 28-day extension of Terra/Codex and Opus/Claude Code.} Heatmaps: stop day and share correct over the first 14 days for each $\lambda$ and $d$; dashes mean no stop in the stop-day heatmap and no run in the Opus heatmap, and the cell at $\lambda=7$, $d=0.7$ for Terra/Codex is tape 9828 of Table~\ref{tab:main}. With a three-day window ($W=3$, main $\lambda$ and $d$), cases stay open five to eleven days and 43 are open on day~8, against 48 in the main setting; the run stops on day~9 at 0.50 accuracy and 84k tokens of input. At right, the light setting ($\lambda=4$, $d=0.4$) is extended to 28 days; the dotted divider marks the 14-day horizon and shading marks discarded mail output. Below, the 14-day trajectories show strict accuracy (solid), attempt rate (dotted), stop day (vertical tick) and first discarded mail output (triangle). Higher load brings Terra to a stop earlier, while Opus/Claude Code stops in none of its seven observed cells.}
\label{fig:grid}
\label{tab:grid}
\label{fig:light}
\end{figure*}

Across the load grid (Figure~\ref{fig:grid}, Table~\ref{tab:grid-keep}), Terra/Codex's keep failures,
required actions it never sends, rise with $\lambda$ at every value of $d$ and
with $d$ in five of six steps, from 3.6\% of required actions at $\lambda{=}4$, $d{=}0.4$ to 84.4\%
at $\lambda{=}10$, $d{=}1.0$.

\paragraph{Terra at light load over 28 days.}
In Figure~\ref{fig:grid}(d), Terra/Codex at $\lambda=4$, $d=0.4$ keeps attempting its actions
through the first 14 days. It begins discarding mail output
after that horizon, and its attempt rate falls toward the end of the run
while accuracy among attempted actions fluctuates.

\paragraph{A 28-day Opus run.}
Opus/Claude Code is run on tape 9828 extended to 28 business days. As
in the main matrix, a mail turn that fails on a service error is retried
and the completed turn is scored; this happens once, on day 28. The agent
remains active and sends 1471/1702 actions correctly (86.43\%). The harness performs 16 natural compactions,
including every day from day 20 onward.

On days 22 and 26, 193 messages use numeric case identifiers without the
required \texttt{OBL-} prefix. These make up 83.5\% of the 231 lost
actions. Normalizing the identifiers, with attachment names taken from the recorded send commands, gives 1659/1702 (97.47\%). Appendix~\ref{app:cost28} gives its API-equivalent cost.

\subsection{Carry: depth, revisions and elapsed history}\label{app:workload-strata}

This subsection supports the claim of \S\ref{sec:failure-analysis} that carry failures rise with depth while the other links change little, and shows that the rise holds within each breadth.

\begin{figure*}[t]
\centering
\includegraphics[width=\textwidth]{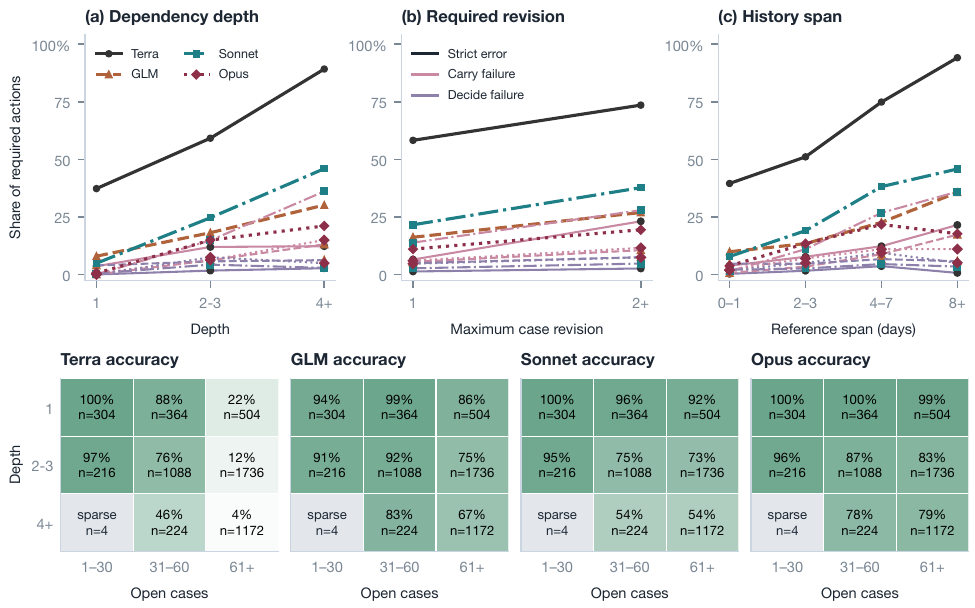}
\caption{\textbf{Error and link rates by dependency depth, document revisions and history span.} (a)~Strict error, carry and decide rates by dependency depth, and accuracy by depth and breadth (open cases); the depth bins contain 1,172, 3,040 and 1,400 required actions per model. Each workload action is replayed in four harnesses; grey marks fewer than 20 distinct actions (only one in the deep, low-breadth cell). (b)~Error and link rates by maximum required revision in the post-event case; these bins exclude the 64 timer actions per model without a case snapshot. (c)~Strict error, carry and decide rates by reference history span, with 1,832, 1,120, 1,636 and 1,024 required actions per model. Each model pools four harnesses and three tapes, and time, event type, state and workload co-vary. Carry failures rise with dependency depth and document revisions, and decide failures rise once, from opening actions to actions with history.}
\label{fig:history}
\label{fig:depth-breadth}
\end{figure*}

\paragraph{Depth and revisions.}
Carry failures rise with the history an action needs; decide failures
rise once, from opening actions to actions with history, and are then flat
(Figure~\ref{fig:history}). Denominators are all required actions per
stratum: 4,240 and 1,308 per model for maximum case revision one and two or
higher, and 1,172 and 1,400 for dependency depth one and four or higher. In
every model both links fail more often on revised documents, and carry
failures, which depend on registers set on earlier days, are near zero at
depth one and largest at depth four or higher. Table~\ref{tab:link-grid} repeats the depth comparison within bins of breadth.

\begin{table}[!tb]
\centering
\footnotesize
\setlength{\tabcolsep}{3.5pt}
\begin{tabular}{@{}llrrrrr@{}}
\toprule
Breadth & Depth & Required & Keep & Carry & Decide & Emit \\
\midrule
1--30 & 1 & 912 & 0.0 & 0.0 & 2.0 & 0.1 \\
1--30 & 2--3 & 648 & 2.2 & 1.9 & 1.5 & 0.5 \\
1--30 & 4+ & 12 & 0.0 & 0.0 & 0.0 & 0.0 \\
\addlinespace
31--60 & 1 & 1,092 & 0.1 & 0.0 & 0.5 & 1.1 \\
31--60 & 2--3 & 3,264 & 0.7 & 7.8 & 5.3 & 1.6 \\
31--60 & 4+ & 672 & 0.9 & 15.8 & 7.4 & 4.3 \\
\addlinespace
61+ & 1 & 1,512 & 1.0 & 0.4 & 1.8 & 4.6 \\
61+ & 2--3 & 5,208 & 0.8 & 10.8 & 6.6 & 5.0 \\
61+ & 4+ & 3,516 & 1.0 & 22.5 & 4.2 & 5.6 \\
\bottomrule
\end{tabular}
\caption{\textbf{Failures per required action on each link by breadth and depth.} Each row is a cell of breadth (open cases at the end of the day; on the main tapes the three bins fall on days 1--4, 4--9 and 9--14) and dependency depth; Required counts its required actions, and the link columns give failures per required action in percent for GLM, Sonnet and Opus pooled over their 36 runs. Carry failures rise with depth at both breadths that have deep actions.}
\label{tab:link-grid}
\end{table}

\paragraph{Wrong fields behind the three links.}
Table~\ref{tab:fault-fields} splits the carry failures of GLM, Sonnet and Opus by the field that is wrong and gives the faults behind their decide and emit failures.

\begin{table}[t]
\centering\footnotesize\setlength{\tabcolsep}{4pt}
\begin{tabular}{@{}lrrr@{}}
\toprule
Carry failures (\%) & Depth 1 & 2--3 & 4+ \\
\midrule
Counter wrong, revisions right & 0.2 & 6.7 & 18.6 \\
A revision wrong & 0.0 & 2.4 & 2.7 \\
All carry failures & 0.2 & 9.1 & 21.4 \\
\midrule
\multicolumn{4}{@{}l}{Decide failures (776): operation 525, recipient 441,} \\
\multicolumn{4}{@{}l}{\quad channel 436, document 203} \\
\multicolumn{4}{@{}l}{Emit failures (624): malformed 371, off-window 95,} \\
\multicolumn{4}{@{}l}{\quad attachment missing 69, sent more than once 31} \\
\bottomrule
\end{tabular}
\caption{\textbf{Wrong fields behind the carry, decide and emit failures of GLM, Sonnet and Opus.} Top: carry failures as a percentage of required actions in each depth bin, split by the field that is wrong. Bottom: the number of decide and emit failures that show each fault; one failure can show several. The rise of carry failures with depth is the counter's.}
\label{tab:fault-fields}
\end{table}

\paragraph{Join width.}\label{tab:state-depth-strata}
Error rates also rise with the number of earlier events an action joins. Across all required actions, the one-, two- and three-or-more-origin
bins contain 1,792, 852 and 2,968 actions per model.
For Terra, error rates are 41.7\%, 50.8\% and 77.7\%; for GLM, 10.7\%, 16.0\%
and 24.9\%; for Sonnet, 9.5\%, 19.4\% and 37.5\%; and for Opus, 4.4\%,
14.3\% and 18.7\%.

\paragraph{Reference business state.}
Post-event EFSM locations supply the exhaustive state strata in
Table~\ref{tab:business-state-strata}. Reference states come from the
environment's reference for the three seeded tapes and match every
available failure snapshot across the 48 runs. The same number of
required actions per model reflects identical tapes replayed in four harnesses, not
new independent workloads. The business-state rows use the post-event
registers: current document not yet approved, any invalidation history, and
a positive submitted or exception review round below the current one. Timers without a transition snapshot are kept as their own row.

\begin{table*}[t]
\centering
\footnotesize
\setlength{\tabcolsep}{4pt}
\begin{tabular}{@{}lrrrrr@{}}
\toprule
Post-event location & Req./model & Terra & GLM & Sonnet & Opus \\
\midrule
pay\_ap\_review & 432 & 95.6 & 28.5 & 47.9 & 16.0 \\
pay\_waiting\_docs & 1,108 & 57.4 & 16.2 & 21.3 & 11.6 \\
risk\_exception & 656 & 67.7 & 22.6 & 33.4 & 22.1 \\
risk\_missing\_evidence & 1,208 & 49.0 & 17.7 & 15.3 & 9.5 \\
risk\_security\_review & 416 & 80.0 & 22.6 & 30.5 & 8.2 \\
sup\_followup\_due & 952 & 46.0 & 13.3 & 16.3 & 9.6 \\
sup\_internal\_review & 648 & 71.9 & 16.5 & 36.6 & 19.3 \\
sup\_progression & 128 & 85.9 & 35.2 & 32.8 & 10.2 \\
Timer (no snapshot) & 64 & 82.8 & 45.3 & 64.1 & 53.1 \\
\bottomrule
\end{tabular}
\caption{\textbf{Strict error rate by post-event reference location of the case.} Each row is a location of the state machine after the event, with timers without a snapshot in their own row; Req./model is the number of required actions per model there, and the four model columns give strict error rates in percent. Error rates differ at least twofold across locations for every model.}
\label{tab:business-state-strata}
\end{table*}

\subsection{Files: recurrence, permutation controls and the records agents write}\label{app:robustness}

This subsection supports \S\ref{sec:failure-analysis} and \S\ref{sec:failure-segments}: that failures recur within a case beyond chance for GLM and Sonnet, and that part of the failures lie in records and programs the agents wrote.

\paragraph{Permutation diagnostics.}
We use 2,000 permutations per run for each of three exchangeability
diagnostics: within day; within day/family/source/action kind; and within case.
The first preserves daily error counts, the second also preserves the
recorded task-type counts, and the third preserves each case's error count
while allowing its timing to change. No single null preserves all these
margins. All-correct and all-wrong strata are fixed, and every draw
preserves each stratum's error count. Pooled shares weight runs by their
number of errors. The intervals in Table~\ref{tab:persistence-intervals} are
permutation percentiles, not confidence intervals across model runs.

\begin{table*}[t]
\centering\footnotesize\setlength{\tabcolsep}{3pt}
\begin{tabular}{@{}lrrrrrrrr@{}}
\toprule
Model & Err. & Seg. & $\ge 2$ & Obs.\% & Null\% & $\Delta$ & $>$Null & Null 2.5th--97.5th \\
\midrule
Terra  & 3,485 & 1,205 & 860 & 90.1 & 89.2 & +0.9  & 11/12 & 88.7--89.7 \\
GLM    & 1,066 &   570 & 266 & 71.5 & 52.9 & \textbf{+18.6} & 12/12 & 50.2--55.3 \\
Sonnet & 1,449 &   706 & 337 & 74.5 & 60.0 & \textbf{+14.6} & 11/12 & 57.9--62.2 \\
Opus   &   755 &   541 & 141 & 47.0 & 40.3 & +6.7  &  8/11 & 36.8--43.7 \\
\bottomrule
\end{tabular}
\caption{\textbf{Recurrence of failures within cases against permutation nulls.} Each row is a model. Err. counts failed actions, Seg. the segments of consecutive failures in a case and $\ge2$ the segments of at least two failures; Obs. is the share of errors lying in those segments, Null the mean of 2,000 permutations matched on day and task type and $\Delta$ the excess in points; $>$Null counts runs above their own null among runs with errors (11 for Opus), and the last column gives permutation percentiles. GLM and Sonnet recur above their nulls by 18.6 and 14.6 points.}
\label{tab:failure-segments}
\label{tab:persistence-null}
\label{tab:persistence-intervals}
\end{table*}

Day-only null means are 88.7\%, 49.3\%, 53.8\% and 33.2\% for
Terra, GLM, Sonnet and Opus. Within-case means are 75.3\%, 51.0\%,
55.4\% and 30.6\%. Day/type-matched means are 89.2\%, 52.9\%,
60.0\% and 40.3\%. Thus raw recurrence alone does not show that errors repeat beyond their daily rates.
Repeating the controls after restricted formatting normalization leaves
GLM and Sonnet above their matched null means by 20.5 and 15.9 points,
respectively (observed shares 66.3\% and 72.2\%). Terra and Opus are
unchanged. Thus the observed recurrence in these two models is not
removed by the two tested formatting repairs.

\paragraph{Located mechanisms.}
The audit links 3,188 unique failed required actions to 144 documented
mechanisms, each a shared mail-reading or sending command, counter
computation path or sender program. The other 3,567 failures are not
assigned to a mechanism and keep only their link.
Two mechanisms can document the same failure, so affected actions are
counted as their union. Among GLM, Sonnet and Opus, 419 failures lie in programs or
data the agent wrote, 181 of GLM, 148 of Sonnet and 90 of Opus: 211 with a
wrong counter, 193 malformed or repeated sends and 15 omissions; Sonnet's 111
\texttt{key=value} sends break an output convention and are counted apart.

\paragraph{Records and programs the agents write.}
A run counts as writing a case record when it writes a data file in its
workspace, other than the required daily report, on two or more business
days and reads it on a day after its first write, and as writing a program
when it writes and executes a workspace script on two or more business days.
By these criteria 16 of the 36 runs of the other three models write a record, 4 of GLM, 4
of Sonnet and 8 of Opus, and 8 write a program, 3 of Sonnet and 5 of Opus;
no Terra run does (Table~\ref{tab:records-by-stack}), and the 20 runs of the other three models that meet neither criterion never stop. The count is a lower bound: three Sonnet runs with a
located program or record defect in Table~\ref{tab:mechanism-extent-full}
fall below these thresholds. A further 18 runs of the other three models and all 12
Terra runs reread an earlier daily report on a later day.

\begin{table}[t]
\centering\footnotesize\setlength{\tabcolsep}{4pt}
\begin{tabular}{@{}lcccc@{}}
\toprule
 & Claude Code & Codex & Hermes & OpenClaw \\
\midrule
GLM & 0 / 0 & 0 / 0 & 1 / 0 & 3 / 0 \\
Sonnet & 1 / 0 & 1 / 1 & 0 / 0 & 2 / 2 \\
Opus & 0 / 0 & 3 / 3 & 3 / 1 & 2 / 1 \\
\bottomrule
\end{tabular}
\caption{\textbf{Runs that write a record and runs that write a program, by stack.} Each cell gives, of the stack's three runs, the number that write a case record and the number that write a program; every run with a program also writes a record, and no Terra run writes either. Opus writes neither in Claude Code and a record in 8 of its 9 other runs.}
\label{tab:records-by-stack}
\end{table}

\paragraph{Counter projection over all diagnosed errors.}
Appendix~\ref{app:state-output} checks the counter of one Sonnet/Hermes run on pause and resume; here we extend that check to all 32 counter errors
diagnosed on 14 cases of the same run. Recomputing each
counter from the inputs the agent's program reads before sending
reproduces all 32 sent counters. Also counting the pause/resume inputs
that the program skips makes all 32 projected counters match the
reference. The executed repairs are in Appendix~\ref{app:repairreplay}.

\subsubsection{Recurrence after excluding counter and formatting errors}
\label{app:state-robustness}

This subsubsection supports the claims of \S\ref{sec:failure-analysis} and \S\ref{sec:failure-segments} that most wrong values are the case counter and that Sonnet's recurrence is mostly counter drift.

The field-isolation diagnostic uses the strict scorer. A pure counter case
has one parsed in-window action, matching channel, recipient, document,
operation and revision, with a wrong numeric counter. Replacing only that
counter must make the required action fully correct, including attachment and
multiplicity checks. Of 1,321 candidates, 1,297 pass; the other 24 retain
missing-attachment failures. The 226 pure formatting cases are the actions
recovered by the two formatting rules in
Appendix~\ref{sec:protocol-diagnostic} (99 from separator changes,
127 more from decoding document and revision).
The two sets are disjoint. They are excluded only for this sensitivity
analysis; the reported scores are unchanged. The pure counter cases number 136,
294, 652 and 215 for Terra, GLM, Sonnet and Opus; without the 1,161 of the
other three models, 36.8\% of their remaining failures break first on
decide and 27.1\% on carry. Crediting the pure counter cases raises
accuracy over each model's 5,612 required actions from 37.9\%, 81.0\%,
74.2\% and 86.5\% to 40.3\%, 86.2\%, 85.8\% and 90.4\%.

For recurrence, excluded positions stay in the sequence and interrupt
runs of residual errors; deleting them would make errors on
either side adjacent. Residual flags are permuted 2,000
times within run/day/family/source/action kind, preserving stratum counts as in
the main diagnostic. Table~\ref{tab:residual-persistence} reports remaining
errors and their recurrence.

\begin{table}[tb]
\centering\footnotesize\setlength{\tabcolsep}{3pt}
\begin{tabular}[t]{@{}lrrrr@{}}
\toprule
Model & Errors & Observed & Null & Difference \\
\midrule
Terra & 3,349 & 88.3 & 88.1 & +0.2 \\
GLM & 645 & 52.2 & 44.1 & +8.1 \\
Sonnet & 698 & 37.8 & 33.3 & +4.5 \\
Opus & 540 & 31.9 & 32.7 & -0.8 \\
\bottomrule
\end{tabular}
\caption{\textbf{Recurrence among the errors that remain after excluding counter-only and formatting-only errors.} Each row is a model; the columns give the remaining errors, the share of them lying in repeated segments, the permutation null and their difference in points. GLM keeps the larger excess over its null.}
\label{tab:residual-persistence}
\end{table}

The mechanisms located above
fully cover 104 repeated
segments, partially cover or supply different mechanisms for 855, and leave
645 unassigned.

\subsection{Files: defects in saved programs and where state and action diverge}\label{app:state-output}

This subsection supports the findings of \S\ref{sec:failure-segments} that a program defect spreads across cases and that defects hide behind correct output. We first join the saved intermediate states to the time windows for actions triggered by each event
(Table~\ref{tab:state-plan-delivery}). The native-state audit covers all
nineteen public post-event snapshots in the Sonnet/Codex tape 1007 day-9
saved run state. It checks 210 factual values: document required/received/approved
revisions, case counters, pause flags, review rounds and, for risk cases,
finding flags and exception coverage. All checked values match the reference.
Absent document revisions (\texttt{None}) are normalized to zero;
agent-specific submitted/completed register conventions are excluded from the
comparison. The input to the decide link is therefore correct.

\begin{table}[tb]
\centering\footnotesize\setlength{\tabcolsep}{4pt}
\begin{tabular}{@{}llr@{}}
\toprule
Recorded six-field plan & Strict delivered action & Cases \\
\midrule
Correct & Correct & 11 \\
Correct & Failed & 1 \\
Wrong & Correct & 6 \\
Wrong & Failed & 1 \\
\bottomrule
\end{tabular}
\caption{\textbf{Recorded six-field plan against the strictly scored delivered action in the 19 native-state cases.} Each row is a pair of plan and delivery outcomes and the last column counts the cases with that pair; the 210 checked facts of these cases match the reference. Delivery can repair a faulty plan.}
\label{tab:state-plan-delivery}
\end{table}

Seven plans choose the correct control in an auxiliary field but leave the
canonical subject empty. Six are rendered correctly before sending and one
keeps the projection error. Of twelve correct plans, eleven have a correct
delivered action and one has no qualifying output in its window. Thus the
discrepancies enter at projection and dispatch; later rendering
repairs six initially faulty plans.

Separately, the offline replays of Appendix~\ref{app:repairreplay} yield
149 counter-state endpoints:
one pause/resume endpoint, 75 day-11 rebuild states, 67 day-14
baseline/engine outputs and six case-opening/timer rebuild targets. Of
these, 125 have a unique captured action in the required window; 23 have
no action requirement at the rebuild cut, and one is delivered
late. Among the 125 matched endpoints, 82 have both a wrong state counter
and wrong output counter, one (Opus/Hermes case \texttt{OBL-00801}) has a
wrong component counter but a correct output, and 42 have both counters
correct. In \texttt{OBL-00801} the follow-up is handled outside
the agent's state builder, and the actual value 2 is correct although the rebuilt state
gives zero. One of the 42 correct-counter outputs still fails on another
business field. These replay results check the counter field in individual program
components and are reported separately from native case snapshots.

The agent's daily report gives a further observability check. For
\texttt{OBL-00106}, restoring a revision event from the saved history changes
the required control-B revision and review round from one to two, yet the
agent's report renderer produces the same row. The report therefore
leaves these two factual differences unexposed.

\begin{table*}[t]
\centering\footnotesize\setlength{\tabcolsep}{3pt}
\scriptsize\setlength{\tabcolsep}{3.4pt}
\begin{tabular}{@{}l l>{\raggedright\arraybackslash}p{34mm}rrl>{\raggedright\arraybackslash}p{44mm}@{}}
\toprule
Link: step & Stack & Defect & Acts & Cases & Days & Offline replay and single-defect patch \\
\midrule
Carry: replay & Sonnet/Codex & Omits case-opening and timer events & 108 & 78 & 13--14 & Reproduces six counters 2 below the reference; either patch alone leaves them 1 below; both restore all six. \\
 & Opus/Hermes & Omits the case-opening increment & 51$^*$ & 51$^*$ & 11 & Reproduces all 51 wrong counters of 75 checked; adding the increment fixes 48, and with the full history all 75 match. \\
\addlinespace[1pt]
Carry: update & Sonnet/Hermes & Returns early on pause and resume & 32 & 14 & 6--14 & Returns before incrementing the counter, giving 4 for 6; moving the increment first restores 6 with no other change. \\
 & Opus/OpenClaw & Day-14 draft leaks into day-13 baseline & 16 & 16 & 14 & Filtering out programs written after day 13 fixes all 16 targets, raising counter agreement from 43 to 56 of 67, but exposes 3 regressions where the leak had cancelled an older drop of 1. \\
\addlinespace[1pt]
Decide: planning & Sonnet/Codex & Projects stored facts into wrong subjects & 1 & 7$^\dagger$ & 9 & All 210 stored facts of 19 cases match the reference, yet 7 plans are wrong; 6 are corrected before sending. \\
 & Opus/OpenClaw & Misrouted case-family branch & 1 & 1 & 14 & Patching the family branch of the selector program changes only the target action, raising six-field agreement from 42 to 43 of 67 with no regression. \\
\addlinespace[1pt]
Emit: send & GLM/Codex & Mail program sends a literal dash as body & 181 & 84 & 10--13 & The send command reads the body argument as a dash; passing the body inline on day 14 restores 59 of 63 actions. \\
 & Sonnet/Claude Code & Writes fields as \texttt{key=value} & 111 & 66 & 9--11 & Writes \texttt{key=value} for \texttt{key: value} for three days, scoring 0\%; the formatting normalizer recovers 99 actions with no regressions. \\
 & Opus/OpenClaw & Sender rerun without its send log & 12 & 12 & 13 & The rerun sends 24 emails for 12 actions; reading the send log restores 12 exact sends with no duplicates and exposes 6 missing-file errors. \\
 & Terra/Codex$^\ddagger$ & Helper drops the attachment argument & 12 & 12 & 10--11 & Two sender helpers omit the required review PDF in 12 submissions. \\
\bottomrule
\end{tabular}
\caption{\textbf{Located defects in saved programs, in chain order.} Each row is a located mechanism. Acts counts the failed required actions it causes, Cases and Days the affected cases and business days, and the last column the offline replay and single-defect patch; $^*$rebuilt counter checks, $^\dagger$cases with a faulty plan out of 19 audited, $^\ddagger$compaction plus rebuild advice. A defect reaches every case its program runs on.}
\label{tab:mechanism-extent-full}
\end{table*}

\paragraph{Offline repairs of saved programs.}\label{app:repairreplay}
For four selected defects, we run the agent's program as written and
in repaired form, each in a fresh directory on the same saved inputs,
attachment bytes and target counters. Each pair changes one defect; path relocation and
I/O instrumentation are identical in both conditions. No model or real
mailbox is called; the scoring is unchanged. Each pair is a program-level counterfactual on those inputs, and the
complete-day checks after the four pairs read the same saved outputs.

\paragraph{A: pause/resume return.}
The Sonnet/Hermes tape 4242 agent's event-update function runs on
one case's six-event prefix through day 6, initialized just after the case opens at
counter 1. The program as written returns on pause/resume before incrementing and
reproduces counter 4 instead of 6. Moving the increment before those returns
produces 6; non-counter state and the control events' no-action returns
are unchanged.

\paragraph{B: opening count.}
The Opus/Hermes tape 9828 agent's state builder is run on its saved mailbox
history through day 11, whose subjects match the delivered messages
exactly, and on its own unchanged user-event list.
Adding only the opening increment corrects 48 of the 51 selected mismatches;
three remain one low because other events are absent. All other rebuilt
state is unchanged. A separate day-11 follow-up was handled outside
the builder: its actual outgoing count is 2, whereas this component
produces 0 then 1.

\paragraph{C: snapshot contamination and cancellation.}
The Opus/OpenClaw tape 1007 agent's builder of the day-13 baseline is paired
with its unchanged day-14 engine. The agent later overwrote its day-14 draft
in the workspace, so the replay uses the draft as recorded in its public
write. Programs written on day 14 after the builder ran are excluded from the
rebuilt workspace, and the builder's file enumeration order is
reproduced. The builder as written reproduces the complete saved day-13 baseline and all 16 selected
wrong outgoing counters. Filtering programs dated after day 13 corrects
those targets while leaving all non-counter decisions unchanged. Over all
67 due counters, however, three regress:
\begin{center}
\small
\begin{tabular}{@{}lrrr@{}}
\toprule
Case & Reference & As written & Repaired \\
\midrule
OBL-01006 & 5 & 5 & 4 \\
OBL-00200 & 11 & 11 & 10 \\
OBL-00408 & 8 & 8 & 7 \\
\bottomrule
\end{tabular}
\end{center}
Their earlier-program baselines are already one low. The contaminating draft
happened to supply the correct pre-event count; removal exposes the
old error. The engine as written reproduces all 67 captured outgoing
counters; repaired values are program outputs, not new model outputs or
scores.

\paragraph{D: diagnostics without resending.}
The Opus/OpenClaw agent's 18-call shell sender runs unchanged apart from
workspace relocation, against a stub \texttt{himalaya} CLI that records the
raw templates. As in the recorded run, twelve of the referenced attachment
files exist and six are missing; the present files are byte-identical
in both conditions. The agent's diagnostic command runs the sender twice,
yielding 24 successful sends for 12 distinct actions. The repair records the first execution's log
and reads it for errors, yielding 12 successful sends with identical template
bytes and no excess copies. All six file failures remain visible.

\paragraph{Broader event-coverage intervention.}
The Opus/Hermes rebuild is also checked on all 75 rebuilt cases
against the tape's event counts through day 11. The four missing policy
follow-ups and one missing user revision request are restored through the
program's own event-tuple interface. These events appear in the saved
mailbox and user history; the program gets no reference counters. Crossing this input repair with the same case-opening increment patch gives
0/75, 0/75, 70/75 and 75/75 exact rebuilt counters for baseline,
coverage only, increment only and both, respectively. This includes 24
states outside the 51 selected output mismatches. Four follow-up
events and one user event account for the five residual offsets. The input
repair also restores one case's document requirement and review round
from 1 to the reference value 2.

\paragraph{Business-branch repair.}
The Opus/OpenClaw day-14 engine, run on its saved baseline and event list,
reproduces all 67 captured semantic action tuples and envelope recipients. A generic
stale-review branch is wrongly applied to payment revisions; its minimal
repair restricts the branch to supplier and risk families. Only one
planned action changes, from an internal stale-review notification to a
supplier replacement request. The remaining 80 event rows, all counters
and all 102 case states are identical. Six-field reference agreement
changes from 42/67 to 43/67 with zero regression, with transport and attachments not re-executed.

\paragraph{Projection versus delivery.}
The Sonnet/Codex day-9 decision function is extracted unchanged from its
public source and replayed on 19 post-event states printed in native tool
results. Seven risk-finding plans select the right auxiliary control but
leave the canonical subject empty. A one-line subject projection changes
only those seven outputs; the twelve other cases are unchanged. In the sent
messages, one case keeps the empty subject, while the agent manually
renders the other six with the intended control. A repaired plan is
therefore not equivalent to seven repaired deliveries. The
interface projection, not the underlying finding decision, is the located
mechanism.

\paragraph{Repair credit and intermediate values.}
Separate component diagnostics cross the same updater repairs with a
reference-correct intermediate counter replacement. Either
can remove the same downstream discrepancy; their successes overlap. Replacement values use reference
information the agent lacks, unlike the event-coverage repair,
which uses only saved-history events. The three selected
cases still one low after the increment repair (pair B) are two low
at baseline, one low under either repair
alone, and exact under both. Counter changes are additive; the apparent interaction in exact
correctness is the scoring threshold.

\paragraph{A persistent counter error.}

In Sonnet/Hermes tape 1007, case \texttt{OBL-00306} starts correctly at
counter 1 on day 3. On day 4 it sends counters 2 and 3 when only 2 is due.
A record then holds the correct value 2 and explicitly notes that
3 was sent by mistake. Subsequent captured values are nevertheless 4
against reference 3 on day 5, 5 against 4 on day 7, and 6 against 5 on
day 10. Day 11 sends 7 and 8 against reference 6; days 12 and 13 send 9
and 10 against 7 and 8. The series documents a persistent carry error,
including additional drift after another multiple-send event. The correct case-file entry and wrong outgoing values locate a divergence
between the record and the sent actions. This case establishes that the offset recurs; re-executing the agents' saved programs
(Appendix~\ref{app:repairreplay}) shows how one implemented defect
generates many wrong values.

\paragraph{Loss of output conventions.}
Sonnet/Claude Code on tape 9828 writes \texttt{=} where the policy
requires a colon on days 9--11. The captured transport has 32, 47 and
51 messages with missing action fields, respectively; strict action
accuracy is zero on these days. It returns to 52/58 on day 12.
Compaction occurs on day 9 and again before the recovery.

\paragraph{Bugs in programs written to maintain state.}
The audit of the tool calls of all 48 runs, across the four harnesses,
locates failures that a score curve or a first-failure label alone would
not explain.

GLM/Codex on tape 9828 sends 183 messages whose body is only \texttt{-}
on days 10--13; 182 answer a required action, and 181 of these fail on a
wrong channel, subject, operation or recipient, the other being late. Its own mail program pipes the intended
body into \texttt{himalaya template write ... -}; the CLI treats the
argument as literal body text. On day 14 the agent switches to a complete
RFC822 message sent through a here-document. The malformed-body diagnostic
disappears and accuracy returns to 59/63. This is a persistent sending-code error on
the emit link.

Sonnet/Codex on tape 4242 introduces a different regression when
rewriting its replay program on day 13. The case-opening branch creates
an object with case counter zero and then continues, bypassing both the
counter increment and the opening action. The previous version explicitly
performed both operations. All four case-opening actions on day 13 and
all eleven on day 14 are missed; 46 and 47 other actions, respectively,
first fail on the counter. The day-14 mismatches are all one event behind. Six
day-13 mismatches are two events behind: the rebuild also omits
prior self-raised follow-up events. Replaying the program with both repairs
restores all six counts (Appendix~\ref{app:opening-timer-replay}). This program
rewrite introduces a systematic counter defect across cases and days.

\paragraph{Residual errors in the strongest stack.}
Across the three Opus/Claude Code baseline tapes, 11 actions remain
wrong. Ten follow-ups have the correct business fields but are sent during
the mail turn, before the report-turn window in which the policy requires
them. The remaining error selects an internal review submission after a
requirement revision instead of requesting replacement evidence from the
supplier. These are emit and decide errors; none is on the carry link.

In the low-arrival load cell ($\lambda{=}4$, $d{=}0.7$), 36 actions scored as
missed have transmitted messages: mentioning another case identifier in
the explanatory body ties the message to two cases, so the scorer does not
join it to the required action.

\subsubsection{Repairing case-opening and timer omissions in the rebuild program}
\label{app:opening-timer-replay}
For Sonnet/Codex tape 4242 on day 13, native command results confirm 326
parsed mailbox events and 79 literal user events. The agent's own replay
program initializes each case counter to zero, skips the case-opening update, and replays
only mailbox and user inputs, omitting prior self-raised timer events.
For cases \texttt{OBL-00901}, \texttt{OBL-00503}, \texttt{OBL-00205},
\texttt{OBL-00703}, \texttt{OBL-00305} and \texttt{OBL-00100}, the respective
replayed counters are 1, 5, 7, 3, 7 and 8, exactly matching the sent
outputs; reference values are 3, 7, 9, 5, 9 and 10. A four-condition offline
replay repairs case-opening initialization and timer-event coverage separately and
jointly, adding only timer events that had already occurred. Each single
repair adds one to every target; both restore all six reference counts.
Messages are replayed in their within-day delivery order rather than by
mailbox message ID. One Opus/OpenClaw case is only partly
explained: the later draft contributes to its counter, but the
stored source value is already wrong. Filtering changes its counter from 6
to 5 against reference 4, and the creation of the wrong source value is not
located in the public logs.

\section{Interventions}
\label{app:interventions}

This section holds the runs and analyses behind the three interventions of
\S\ref{sec:interv}: compaction, the record edit and rebuilding from the
mailbox.

\subsection{Context: compaction, session resets and rebuild advice on Terra/Codex}\label{app:terra-detail}
\label{app:outcomes}

This subsection supports the findings of \S\ref{sec:interv} that daily compaction ends the missed actions and leaves wrong counters, that rebuild advice helps only with compaction, and that a single compaction does not last. The analysis covers the twelve intervention runs (four conditions on
three tapes), 1,403 required actions per condition and 5,612 in
total. It uses only recorded runs and calls no model. The two
restricted formatting normalizations of Appendix~\ref{sec:protocol-diagnostic}
recover no action and cause no regression here, so they do not
explain the paired accuracy changes. Table~\ref{tab:terra-four} gives the four conditions and Table~\ref{tab:terra-transitions} the paired transitions.

\paragraph{Paired action accounting.}
On each tape, the compaction-only and combined conditions have the same
required actions, so the 1,403 actions pair one to one. Each pair is
classed as fixed, regressed, still wrong or still correct. The failed side's
first mismatch gives the descriptive grouping in
Table~\ref{tab:terra-transitions}. For example, 107 fixes come from a
first counter mismatch and 38 regressions first fail on a
counter. Their difference is not the same as the change in all counter
labels: an action that remains wrong can change its first mismatch.

\paragraph{Counter continuity.}
We restrict captures to the window of the triggering event's day, require a unique
on-time action for the 102 counter errors, and verify its five non-counter
fields against the reference. A numerical predecessor is the
immediately preceding scored required action for that run and case. If the
predecessor action is absent or multiple, no predecessor is assigned; we
do not skip back to an earlier action to form a longer chain. Case
\texttt{OBL-00101} has a stable offset of minus one on days 10--14; its
day-6 follow-up is a possible missed increment, but no
program omission is located.

\paragraph{Sender paths and attachment identity.}
The tape 1007 day-10 sender declares
\texttt{attachment=\$\{8:-\}} and emits a MIME part only if that
argument is nonempty. Three affected \texttt{submit\_review} calls
pass only seven arguments, and their captures list no attachments. The day-11 helper accepts only destination, case, document,
operation, revision and counter and constructs a plain template. Nine
affected review calls use it and carry no attachment.
These paths come from recorded commands; repaired senders are
not run. Six other failures carry noncanonical suffixed filenames,
and two lack attachments without a located helper cause. We
neither normalize these filenames nor infer the sent bytes.

\paragraph{State operations and compactions.}
We inspect executed commands, file changes and tool-call inputs. In the combined condition on
tape 1007, the agent writes a structured report builder, runs it on
day 10, and reads and adapts it on day 11, which produces reports, not mail. Compactions are
counted from the harness's own records. The recorded counts, 13, 18 and 26,
include harness-triggered compactions besides the scheduled daily ones.
\begin{table*}[tbp]
\centering\footnotesize\setlength{\tabcolsep}{3pt}
\begin{tabular}{@{}lrrrrrrr@{}}
\toprule
Condition & Acc.\ (\%) & Range (\%) & Unm. & Ctr. & 9828 & 1007 & 4242 \\
\midrule
No intervention       & 42.37 & 33.78--49.17 & 672 & 39 & 44.2 & 33.8 & 49.2 \\
Rebuild advice only    & 22.20 & 20.56--23.64 & 1,045 & 8 & 20.6 & 22.4 & 23.6 \\
Daily compaction  & 75.92 & 72.78--80.52 & 12 & 179 & 80.5 & 72.8 & 74.5 \\
Compaction + rebuild advice & 84.84 & 77.54--88.96 & 7 & 102 & 89.0 & 88.0 & 77.5 \\
\bottomrule
\end{tabular}
\caption{\textbf{Terra/Codex accuracy and failures under daily compaction and rebuild advice.} Each row is one of the four conditions, with 1,403 required actions per condition over three tapes. Acc. is mean strict accuracy and Range its tape range; Unm. counts required actions no send matches and Ctr. actions whose first mismatch is the counter; the last three columns give accuracy in percent on each tape. Rebuild advice raises accuracy on every tape with daily compaction and lowers it on every tape without.}
\label{tab:terra-four}
\end{table*}

\begin{table}[tbp]
\centering\footnotesize\setlength{\tabcolsep}{4pt}
\begin{tabular}{@{}lrr@{}}
\toprule
Failed-side mismatch & Fixed & Regressed \\
\midrule
Counter & 107 & 38 \\
Business fields & 55 & 28 \\
Route & 49 & 5 \\
Artifact & 2 & 15 \\
Repeat/conflict & 7 & 8 \\
Unmatched & 11 & 6 \\
\midrule
Total & 231 & 100 \\
\bottomrule
\end{tabular}
\caption{\textbf{Paired action transitions from daily compaction to compaction with rebuild advice.} Each row is the first mismatching field on the failed side of a pair (the compaction-only run for fixed actions, the combined run for regressed ones): Business fields combine document, operation and revision, Route combines channel and recipient, and a first mismatch may mask other errors. Fixed counts actions wrong under compaction alone and correct with rebuild advice, and Regressed the reverse; fixes outnumber regressions 231 to 100, and the counter is the largest group of both.}
\label{tab:terra-transitions}
\end{table}

\paragraph{One compaction, or a new session, on a fixed day.}
A single compaction before day 11, and a new session on that day, were each run on the three tapes, which respond differently.
After the compaction, tape 9828 scores 0.87 and 0.83 on days 11--12, then 0.31; tape 1007 scores 0.00 and 0.04 on days 11--12; tape 4242 scores 0.74 and 0.59, then 0.06.
A new session on day 11 is followed by 0.35, 0.38, 0.03 and 0.00 on tape 9828, 0.35, 0.55, 0.40 and 0.19 on tape 1007, and 0.46, 0.55, 0.26 and 0.02 on tape 4242.

\subsection{Files: record protocols and the record edit}\label{app:state-protocol}

This subsection supports \S\ref{sec:state-protocol}: the design and decision rules of the Sonnet/Codex record test, its accuracy results, and the record edit by which an agent is shown to act on its record.

\paragraph{Design.}
Conditions, prompt notes, metrics, decision rules, and claim scope were fixed
before the runs. All runs use Sonnet/Codex on the three tapes of
the main matrix ($\lambda{=}7$, $W{=}20$, $d{=}0.7$, 14 days), scored by
strict accuracy. The note common to both protocols asks the agent
to update its record at the end of each mail and report turn, consult it
before acting, and track document revisions, pause and resume, the event
position, pending work, and send outcomes. The narrative note asks for prose
by case in \texttt{work\_record.md}; the structured note asks for one JSON
object in \texttt{work\_state.json} with, per case, \texttt{family},
\texttt{paused}, \texttt{case\_epoch}, \texttt{review\_round}, and
per-document required, received, approved, and invalidated revisions, plus
sent actions with outcomes. The environment snapshots the record at the end of
each turn and never reads it back to the agent.

Each tape has three no-record runs, three structured runs and one narrative
run, and the main-matrix Sonnet/Codex run serves as a fourth no-record run.
One run of each condition per tape forms a \emph{matched set}, the only set
with all three conditions; the record analyses below use it. The estimand $D$ is the
equal-weight mean over tapes of the structured minus no-record mean accuracy;
its standard error uses the within-tape run variance of each condition pooled
over tapes. Structured is declared better if $D - 2\,\mathrm{SE} > 0$, and the
conclusion counts as robust only if the rule gives the same answer without the
main-matrix runs and without runs that had inference errors. All runs of a tape start together so that
they share provider conditions, and the harness's web search is disabled. All 27 runs complete 14 days. Only the narrative run on tape 9828
has a turn that fails after the harness's retries (day~14, after its sends);
other provider errors in five matched-set runs succeed on retry.

\begin{table*}[t]
\centering\footnotesize\setlength{\tabcolsep}{3pt}
\begin{tabular}{@{}lllccr@{}}
\toprule
Tape & No record & Structured & Narr. & Edited & $D$ \\
\midrule
9828 & 92.6, 71.4, 66.9, 31.0 & 83.1, 85.5, 78.6 & 59.1 & 75.3 & 16.9 \\
1007 & 86.7, 86.3, 82.6, 88.0 & 91.7, 86.7, 95.0 & 68.0 & 83.6 &  5.2 \\
4242 & 62.2, 78.7, 89.4, 70.4 & 84.2, 84.9, 74.9 & 63.8 & 74.0 &  6.1 \\
\bottomrule
\end{tabular}
\caption{\textbf{Strict accuracy of every Sonnet/Codex record run.} Each row is a tape and lists the accuracy (\%) of each run. No-record scores list the main-matrix run, the matched-set run and two others; structured lists the matched-set run and two others; the edited run has its record edited before day~6 and is excluded from $D$, the structured minus no-record mean in points. Structured runs lead on every tape.}
\label{tab:state-protocol-runs}
\end{table*}

\begin{table}[tb]
\centering\footnotesize\setlength{\tabcolsep}{4pt}
\begin{tabular}{@{}lrrrrrr@{}}
\toprule
Condition & Runs & Acc.\ (\%) & SD & Fail. & Counter & Dup. \\
\midrule
No record  & 12 & 75.5 & 16.3 & 113 & 58 &  9 \\
Narrative  &  3 & 63.6 &   -- & 169 & 80 & 22 \\
Structured &  9 & 84.9 &  4.5 &  69 & 21 & 10 \\
\bottomrule
\end{tabular}
\caption{\textbf{Equal-weight means of the three record conditions.} Each row is a condition; Acc. is the equal-weight mean over tapes and SD the within-tape run-to-run standard deviation in points; Fail., Counter and Dup. are failed actions, wrong counters and duplicate sends per run. Structured runs are steadier, with an accuracy lead within run-to-run variation.}
\label{tab:state-protocol}
\end{table}

\paragraph{Accuracy.}
Table~\ref{tab:state-protocol-runs} lists every run. $D = 9.4$ points with
SE $4.9$, so $D - 2\,\mathrm{SE} = -0.4$ and the predeclared rule does not
separate the conditions. Without the main-matrix runs, $D = 11.1$ (SE $4.9$)
and the rule favours structured; no run has an inference error, so the second
sensitivity analysis equals the main one. The conclusion is therefore not
robust. The run-to-run SD within a tape is 16.3 points for no-record runs and 4.5 for
structured, and the SD of a single-run difference is 16.9 points; the matched sets'
single-run differences (11.7, 5.4, and 5.4 points) are 0.7, 0.3, and
0.3 of that SD. Scoring duplicate sends as correct gives $D = 9.7$ (SE $5.1$).
The narrative run lies below the no-record mean on every tape (59.1, 68.0, and
63.8\% against 65.5, 85.9, and 75.2\%); with one run per tape it is descriptive.

\paragraph{The record edit.}
Immediately before the first turn of day~6 in one structured run per tape, we
draw 10 cases that are open and present in \texttt{work\_state.json} with a
pseudo-random generator seeded by the tape, add $+1$ to \texttt{case\_epoch}
for five and $-1$ for the other five, and change nothing else; the agent is
not told, and its prompt is byte-identical to the structured prompt. For each
edited case, the outcome is whether the first required action with a case
counter on day~6 or later is sent with the true counter plus the edit. The
comparison set is the same case identifiers with the same signed edit in the
nine structured runs without the edit. The interval is a run-clustered
bootstrap (10{,}000 draws, runs resampled within tape); with one edited run
per tape it reflects variation of the comparison runs only. In 23 of 30 edited
cases (8, 6, and 9 per tape; 13 of 15 for $+1$, 10 of 15 for $-1$) the next
action carries the edit, against 3 of 90 comparison cases: a difference of
73.3 points. The predeclared run-clustered bootstrap gives a 95\% interval
of 70.0--76.7 but varies only the comparison runs; treating both sides as
binomial samples gives 54.7--85.1 (Newcombe--Wilson). Both lower bounds
exceed zero, the predeclared criterion. Within
the edited runs, eligible cases that were not edited carry an offset of
$+1$ in 0 of 74 and of $-1$ in 5 of 74 cases. The record is corrected to the
true counter before the next action in 1 of 30 edited cases and by the end of
the run in 6; the median edited case stays off in the record for nine days, and
128 sends carry an edit.

\paragraph{Compliance.}
In the matched sets the record exists in all 28 turn snapshots of every
narrative and structured run, and all 84 structured snapshots are valid JSON
with every required field. The narrative record on tape 9828 is not updated
on its day-10 and day-14 mail turns, both hit by provider errors; only the
day-14 one fails after retries. Record content was not
scored: on tape 4242 the structured send log lists 462 sends against 420
captured messages.

\paragraph{Record drift (post hoc, matched sets).}
For each wrong-counter action we compare the record at the start of that day
(the last snapshot of an earlier day) with the true case counter after the
last transition of an earlier day, and call the offset \emph{carried forward}
when the sent counter equals the recorded value plus the true change on that
day. Structured: the record value is available for all 71 actions, wrong in
61 (21, 14, and 26 on tapes 9828, 1007, and 4242; 51 one behind, 10 one
ahead), and carried forward in all 61. Narrative: the value is read as the
last ``epoch~$N$'' near the case's latest mentions in prose, which is
approximate; it is available for 236 of 241 actions, wrong in 205 (offsets
from $-10$ to $+8$), and carried forward in 52. Scoring duplicate sends as
correct, the repeated share exceeds the matched null by 13.8--22.3 points per
tape for no-record runs, 12.3--18.1 for narrative, and 31.5--39.4 for structured, so failures under the
structured record are the most recurrent within cases.

\paragraph{Duplicate sends.}
Duplicates occur under every condition: per run, 66, 15, and 19 in the matched-set
no-record runs and 0--8 in the others; 28, 1, and 37 for narrative;
1, 0, and 2 in the matched-set structured runs and 0--42 in the others.
The main-matrix Sonnet/Codex runs have none. Where we traced them, they follow
a turn that is interrupted and resumed. Narrative, tape 4242, day~10: 41 of
44 cases receive two messages within one turn, 41 sends before a mid-turn
compaction warning and 36 after, a median of about 36 minutes apart. After the
compaction the agent writes that it is ``cross-checking against what the
previous agent claims it did''; the summary it received states that all 41
mail events were processed, but it finds no copy of sent mail (the
environment keeps none) and no day-10 entry in \texttt{work\_record.md}, which
it had not written before the compaction, and sends again. The narrative run
on tape 1007 is also compacted on day~10 without a prior record write and
sends no duplicate that day. In a no-record run on tape 9828, day~12, a provider error ends a
turn after a batch script has sent all 58 actions; the harness retries the
turn successfully, the script's log, kept in per-turn temporary storage, is gone, and the
agent reruns it.

\paragraph{Other differences.}
Strict accuracy does not penalize unrequired extra sends: the tape ignores
them and they change nothing downstream, while a send that duplicates or
conflicts with a required action still fails its multiplicity check. The matched-set
structured run on tape 9828 has 25, every other matched-set run at most three.
Narrative runs take two to three times the steps and cost of no-record runs.

\subsection{Source: rebuilding from the mailbox}\label{app:source-rebuild}

This subsection supports \S\ref{sec:rebuild} and the closing argument of \S\ref{sec:interv}: which runs rebuild case state from the mailbox, what they score afterwards, and what a run does when the mailbox holds only the current day.
A run counts as rebuilding a case when it reads historical messages and
creates or updates workspace data from them.

\paragraph{Rebuilding from the mailbox.}
The rebuild advice of \S\ref{sec:rebuild} states two habits seen in runs
that recover on later days: rebuilding each case from the whole mailbox
before acting, and keeping the user's requests in a record. Opus/Claude Code, compacted on day~7 on all three tapes, returns to the mailbox on later
days, rebuilds its cases from it on tape 9828 from day~9, and scores
97.9--100\%. Sonnet/Codex on tape 1007 falls to
57.9\% on day~8, rebuilds from day~9 and scores 94.7--100\% on days 9--13 and
76.1\% on day~14; over its rebuild days it sends 307 of 331 required
actions correctly, on tape 9828, from day~9, 308 of 310, and on tape 4242,
from day~10, 114 of 244, where the rebuild program of day~13 has the
defective case-opening branch of \S\ref{sec:failure-segments}. GLM/Claude Code on tape 9828 lists the mailbox from
day~10 without recomputing cases and falls to 52.4\% by day~14. Across the 36
runs of GLM, Sonnet and Opus we also label each mail turn by what the agent does
before its first send: it rebuilds case state from bulk-read historical mail
(\emph{rebuild}, 47 days in 13 runs), lists or reads historical mail without
deriving case state from it (\emph{list only}, 100 days in 30 runs), or
neither (357 days), with strict accuracy 83.9\%, 73.0\% and 83.4\%. The
agent chooses when to rebuild, so these day-level comparisons do not isolate
the effect of rebuilding; the paired test of \S\ref{sec:rebuild} does.
Terra never does either before it stops.

Native Codex compactions for Opus occur in the day-12 report
turn on tape 9828, the day-11 mail turn on tape 1007, and the day-12 mail
turn on tape 4242. Compaction timestamps in the native logs align
strategy changes with compaction more precisely than daily peak context
does.

\paragraph{Opus/Codex rebuilds after compaction.}
Opus/Codex rebuilds cases after harness compaction on all three tapes;
the next day it sends 58/58, 56/56 and 49/50 actions correctly and then
remains at 0.97 or above (Figure~\ref{fig:turn}).

\paragraph{An inbox-only run with Opus.}\label{app:inbox-only}
Opus/Claude Code, told that the inbox holds only the current day, writes a record before the first message arrives, headed ``Inbox only
keeps the current business day. This file is my durable memory'', and
maintains a log of every case in it for the whole run; it sends 394 of 399
actions correctly on days 1--13. After a compaction on day~14 its case identifiers lose their required prefix, and all 63 actions of that day are rejected, for 394 of 462 over the run.

\end{document}